%% file: iclr2027_conference.tex
\documentclass{article}
\usepackage{iclr2027_conference,times}

\input{math_commands.tex}

\usepackage{url}
\usepackage{xurl}
\usepackage{float}
\usepackage[section]{placeins}
\usepackage{array}
\usepackage{booktabs}
\usepackage{amsmath}
\usepackage{amssymb}
\usepackage{graphicx}
\usepackage{multirow}
\usepackage{xcolor}
\definecolor{mydarkblue}{rgb}{0,0.08,0.45}
\usepackage[colorlinks=true,linkcolor=mydarkblue,citecolor=mydarkblue,urlcolor=mydarkblue]{hyperref}
\usepackage{caption}
\usepackage{wrapfig}
\usepackage{tcolorbox}
\tcbuselibrary{breakable}
\usepackage{algorithm}
\usepackage{algorithmic}

\title{Evolving Agent Expertise\\from Conversational Feedback}

\author{%
\textbf{Changyue Wang$^{1}$\thanks{Equal contribution.}\hspace{0.45em}, Runzhong Qiao$^{1\ast}$, Qingyao Ai$^{1}$\thanks{Corresponding author.}\hspace{0.45em}, Mo Yu$^2$,} \\
\textbf{Blaze Chen$^2$, Weihang Su$^1$, Min Zhang$^1$, Yiqun Liu$^1$} \\[4pt]
\textnormal{$^1$Department of Computer Science and Technology, Tsinghua University \quad $^2$Tencent Hunyuan} \\[2pt]
\textnormal{\texttt{cy-wang24@mails.tsinghua.edu.cn}, \texttt{aiqy@tsinghua.edu.cn}}
}

\newcommand{\starmark}{\rlap{\,$^{**}$}}

\iclrfinalcopy
\begin{document}

\maketitle

\begin{abstract}
Deployed Large Language Model (LLM) agents accumulate extensive interaction logs in which user feedback implicitly signals where and how the model should improve.
Learning from such feedback is difficult because the signal is both weak and mixed.
It is weak because it arrives as free-form text with no success oracle, and because each remark covers only a fragment of what a task requires, so a reusable lesson emerges only after many remarks are aggregated.
It is mixed because a single remark may point to a flawed procedure, a missing fact, or a skill applied where it does not belong.
Existing methods each maintain a single kind of store and therefore absorb only part of this signal.
Memory systems retain facts but never distill them into procedures, while skill-evolution methods distill procedures but discard the facts and never learn when a skill should not be applied.
To address this, we present SkillWeave, which learns from feedback logs alone, without a success oracle or parameter updates, by jointly evolving a skill library, an evidence-grounded knowledge base, and the applicability conditions of each skill.
Logs are processed in batches.
Each batch first extracts missing facts, then groups logs into task topics, and finally creates or revises one skill per topic together with the conditions that govern its use.
On user-feedback benchmarks covering legal, academic, and open-domain tasks, SkillWeave outperforms up to eight memory and skill-evolution baselines across three backbone LLMs, and it stays competitive on long-document tasks.\footnote{Code is available at \url{https://github.com/bebr2/SkillWeave}.}
\end{abstract}

\section{Introduction}
\label{sec:intro}

Large Language Model (LLM) agents deployed in production accumulate extensive interaction logs containing user queries, model responses, and follow-up feedback.
These logs represent a rich source of learning signals: the feedback implicitly encodes where the model falls short and how its behavior should change.
Since the backbone model's parameters cannot always be updated in practice, a growing line of work explores how to distill these signals into external memory structures that augment the model at inference time~\citep{ai2025memorybenchbenchmarkmemorycontinual, amem, simplemem}.

However, conversational feedback is a difficult signal to learn from.
Its central difficulty is that the signal is mixed.
A single feedback turn may point to a flawed procedure, a missing fact, or a previously learned skill applied where it does not belong, and these lessons must be written to different kinds of accumulated state.
The signal is also sparse.
Users rarely comment on every aspect of a response, so any one remark covers only a fragment of what a task requires, and a reusable lesson emerges only when remarks from many interactions are aggregated.
Finally, there is no success oracle.
Users react in natural language, and no reference answer or automated judge grades the model's output.

Existing approaches do not jointly evolve reusable task procedures, applicability boundaries, and an evidence-grounded knowledge base directly from reward-free conversational feedback.
Memory systems~\citep{lightmem, simplemem, amem} organize past interactions into retrievable records, enabling the model to recall relevant episodes or facts, but they never distill those records into procedures.
Skill-evolution methods such as AutoSkill~\citep{yang2026autoskillexperiencedrivenlifelonglearning} and SkillOpt~\citep{skillopt} distill interaction patterns into task procedures without maintaining a verified factual store, whereas MemSkill~\citep{memskill} relies on downstream task rewards to learn memory-operation policies rather than task procedures.
Meanwhile, concurrent co-evolution frameworks such as MSCE~\citep{tang2026memoryskillsevidencegroundedcoevolution} and Mem$^2$Evolve~\citep{cheng2026mem2evolveselfevolvingagentscoevolutionary} couple memory stores with skills over online execution trajectories, yet they depend on environment verifiers or scalarized success gates that are unavailable in conversational logs and compress away which specific fact was missing and how a procedure should be revised.

We propose \textbf{SkillWeave}, which maintains two evolving stores from the same log stream: a \emph{skill library} of reusable task procedures and a \emph{knowledge base} of evidence-grounded facts.
Each skill carries its own applicability conditions, so that the lessons about when a skill does not apply are stored alongside the procedure itself.
Logs are processed in batches.
Each batch first extracts missing facts, then groups logs into task topics so that sparse remarks are aggregated before any skill is written, and finally creates or revises one skill per topic.
At inference time, retrieved skills and knowledge augment the frozen backbone.

We evaluate on benchmarks built from user logs, across three LLMs.
SkillWeave outperforms up to eight baselines spanning memory systems and skill-evolution methods on MemoryBench and stays competitive on long-document tasks.
Our contributions are as follows:
\begin{itemize}
    \item We propose a framework that absorbs the procedural, factual, and applicability lessons carried by mixed conversational feedback into a skill library and a knowledge base, without a success oracle or model parameter updates.
    \item We adopt a batch-by-batch update pipeline that aggregates sparse feedback into task topics before writing skills, reducing computation cost and supporting online deployment where logs arrive incrementally.
    \item We demonstrate that SkillWeave outperforms baselines on legal, academic, and open-domain tasks and remains competitive on long-document tasks.
\end{itemize}

\section{Related Work}
\label{sec:related}

\subsection{Memory Systems for LLM Agents}

Research on LLM memory has progressed from simple retrieval pipelines to structured management systems~\citep{kang-etal-2025-memory}.
LightMem~\citep{lightmem} maintains a lightweight memory store with efficient indexing for long-horizon interactions.
SimpleMem~\citep{simplemem} organizes memories as structured summaries updated incrementally from conversation logs.
A-Mem~\citep{amem} introduces an agentic memory architecture that decides when and what to remember.
These systems focus on retaining and retrieving factual or episodic records.
SkillWeave complements this direction by accumulating procedural skills alongside factual knowledge, and by co-evolving the retrieval interface that governs how both are surfaced.

\subsection{Skill Evolution}

A growing paradigm packages procedural knowledge for LLM agents as \emph{skills}: structured documents that specify how to handle a particular task type~\citep{wang2026adaptivemultiresolutionproceduralknowledge}.
During inference, relevant skills are selected and loaded into the LLM context to guide response generation.
Several recent methods learn such skills from agent interactions.
AutoSkill~\citep{yang2026autoskillexperiencedrivenlifelonglearning} extracts and maintains skill documents from experiences.
MemSkill~\citep{memskill} uses a controller trained with reinforcement learning and a ground-truth hard-case buffer to learn memory-operation skills that govern how episodic memories are written and consolidated, rather than inducing downstream task procedures from user remarks.
SkillOpt~\citep{skillopt} optimizes skill documents via scored execution trajectories and validation-set acceptance.
MemSkill and SkillOpt are designed for settings where a task-success signal (reward or validation score) is available, which limits their applicability to open-ended conversational scenarios where no such oracle exists.

Concurrent co-evolution frameworks further couple procedural abstractions with memory stores over multi-step agent rollouts, including MSCE~\citep{tang2026memoryskillsevidencegroundedcoevolution}, which promotes skills across a three-level memory hierarchy, and Mem$^2$Evolve~\citep{cheng2026mem2evolveselfevolvingagentscoevolutionary}, which synthesizes specialized agents and code tools from stored experiences.
Maintaining complementary stores, aggregating multiple episodes before inducing procedures, and tracking applicability conditions are shared principles across these works and SkillOpt.
However, MSCE and Mem$^2$Evolve operate over online action trajectories and gate updates with verifier rewards, scalarized returns, or binary success gates.
In static conversational logs, no environment verifier or re-execution rollout is available, and compressing free-form user remarks into a scalar score discards which specific domain fact was missing and how a procedure should be rewritten.
SkillWeave addresses this offline feedback setting without scalar gates by pairing evidence-grounded fact distillation against an external reference corpus with soft ``Avoid when'' catalog boundaries excluded from lexical scoring (Appendix~\ref{app:positioning}).

\subsection{Learning from Conversational Feedback}

The use of implicit user signals for model improvement has a long history in information retrieval~\citep{bm25}.
For LLMs, recent work has explored learning from user interactions at scale~\citep{wildchat}, including parametric approaches that update model weights directly from conversational feedback via log-driven optimization or self-distillation~\citep{wang2026uno, buening2026aligninglanguagemodelsuser, wang2026cosd}.
In contrast, MemoryBench~\citep{ai2025memorybenchbenchmarkmemorycontinual} introduces a standardized evaluation framework for non-parametric continual learning from accumulated experience under a frozen backbone, enabling systematic comparison of memory and skill methods under a common protocol.
SkillWeave operates within this evaluation paradigm: it uses on-policy interaction logs with feedback as the sole training signal and does not require parameter updates, task-success labels, or preference annotations.

\section{Problem Formulation}
\label{sec:problem}

A Large Language Model (LLM) agent interacts with users over a sequence of sessions.
Each session produces an interaction log $l = (h, q, a, f)$, where $h$ is the conversation history (possibly empty for single-turn tasks), $q$ is the current user query, $a$ is the model response, and $f$ is the user's follow-up feedback.
Feedback $f$ may correct factual errors, request changes in task execution, or flag inappropriate application of prior conventions.
We assume no reference answer and no task-success oracle.
The sole supervision signal is the natural-language feedback embedded in the logs.

Logs arrive as a stream that is processed in batches $B_1, B_2, \ldots$ of fixed size $b$.
The system maintains two persistent stores that evolve across batches.
The \textbf{skill library} $\mathcal{S} = \{s_1, \ldots, s_n\}$ contains reusable task procedures.
Each skill $s$ comprises a textual description $d_s$, a methodology body $m_s$, a set of negative triggers $\bar{t}_s$ specifying when the skill should \emph{not} be applied, and optional knowledge-retrieval directives $r_s$.
The \textbf{knowledge base} $\mathcal{K}$ stores factual entries that the backbone model may lack.
Each entry $k \in \mathcal{K}$ is a short text passage grounded in external evidence.

The backbone model $M$ is frozen throughout, whose parameters are never updated.
All behavioral change comes from the evolving contents of $\mathcal{S}$ and $\mathcal{K}$, which are loaded into $M$'s context at inference time via retrieval.
Processing is divided into an \textbf{accumulation phase}, during which each batch updates $\mathcal{S}$ and $\mathcal{K}$, and a \textbf{deployment phase}, during which $\mathcal{S}$ and $\mathcal{K}$ are frozen and used to augment $M$'s responses.

The goal of accumulation is to produce a skill library and knowledge base such that, when retrieved and presented to $M$ at deployment time, the resulting responses improve over the no-memory baseline across the tasks represented in the log stream.
Since no task-score oracle is available during accumulation, the system must extract learning signals from the feedback text itself.

\section{Methodology}
\label{sec:method}

\subsection{Overview}
\label{sec:overview}

\begin{figure}[t]
    \centering
    \includegraphics[width=\textwidth]{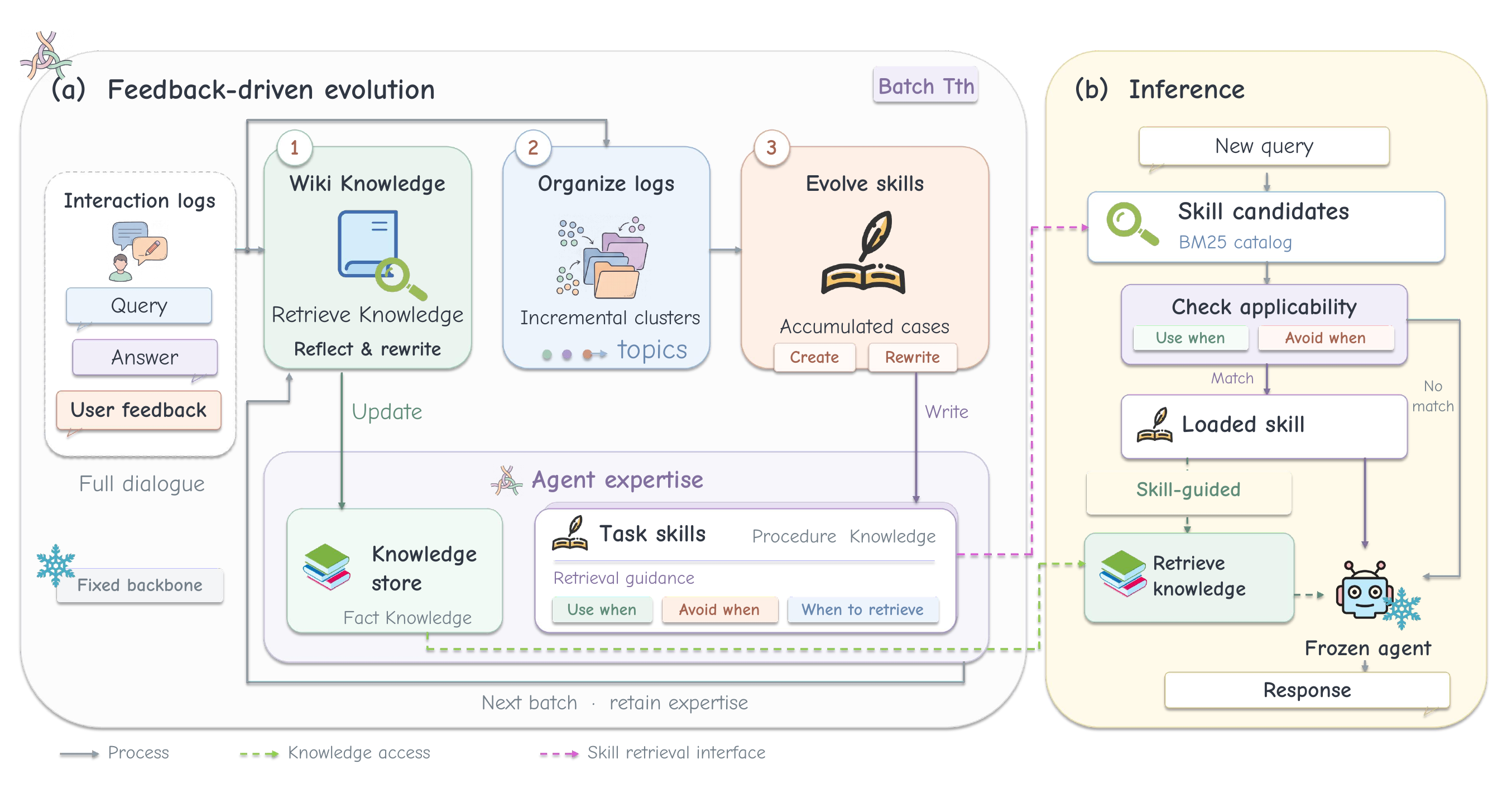}
    \caption{Overview of SkillWeave.
    Interaction logs are processed in batches.
    Each batch first accumulates knowledge entries, then clusters logs and extracts topics, and finally generates or updates skills.
    At inference, skills and knowledge are retrieved on demand to augment the frozen LLM.}
    \label{fig:method}
\end{figure}

SkillWeave organizes experience accumulation as a batch-wise pipeline on the log stream.
Figure~\ref{fig:method} illustrates the full architecture.
For each batch $B_t$, the system executes four steps in a fixed order:

\begin{enumerate}
    \item \textbf{Knowledge accumulation}: each log in $B_t$ is examined for factual gaps.
    When the model identifies a knowledge deficit and retrieved evidence supports the missing fact, the fact is rewritten into a self-contained entry and added to $\mathcal{K}_t$.
    \item \textbf{Incremental clustering}: a single interaction log rarely suffices to define a reusable skill, so logs must first be grouped by task similarity.
    The first batch is clustered from scratch.
    Each log in a later batch joins its nearest existing cluster, and a new cluster is created only when no existing cluster is close enough.
    \item \textbf{Topic extraction}: a cluster may still contain logs that differ in genre or intent, so each cluster that received new logs is further decomposed into one or more fine-grained task topics.
    \item \textbf{Skill generation}: for each topic with enough supporting cases, the model either creates a new skill or rewrites the existing one using all cases assigned to that topic.
\end{enumerate}

The four steps execute in a fixed order within each batch: knowledge accumulation first, followed by clustering, topic extraction, and skill generation.
States from all four steps persist across batches: cluster assignments, topic memberships, the skill library, and the knowledge base carry forward and are incrementally updated as new batches arrive.

\subsection{Knowledge Accumulation}
\label{sec:knowledge}

Conversational feedback often reveals gaps in the model's factual knowledge.
A natural question is why these gaps should be addressed during accumulation rather than by searching a general corpus at inference time.
The difficulty is that a general corpus is vast: retrieving from it with a short user query returns passages that may be irrelevant to the model's actual deficits or require further interpretation.
By reflecting on full interaction logs during accumulation, the system can identify which facts the model specifically lacks for its task distribution and rewrite them into self-contained entries.
The resulting private knowledge base $\mathcal{K}$ is compact and targeted, making inference-time retrieval both faster and more precise.
To prevent unsupported claims from entering $\mathcal{K}$, every entry must be backed by evidence from a reference corpus (e.g., Wikipedia).
For each log $l$ in the current batch, knowledge accumulation proceeds through three steps.

\paragraph{Retrieval.}
The full dialog text, including the feedback turn, is used as a query against a BM25~\citep{bm25} index over the reference corpus.
The top $k_{\text{kb}}$ passages are returned.
If no passage is retrieved, the log is skipped and no model call is made.

\paragraph{Reflection and judgment.}
A single language-model call reads the interaction log together with the retrieved passages.
The model determines whether the interaction exposes a factual gap in its own knowledge and whether the retrieved passages provide supporting evidence.
If both conditions hold, the model rewrites the supported fact into a self-contained entry.
The output is a structured record containing an acceptance flag, a title, and the rewritten text.
Only entries with a positive acceptance flag are written to $\mathcal{K}$.

\paragraph{Storage.}
Accepted entries are appended to $\mathcal{K}$.
Each log is processed independently within a batch.
For benchmarks whose tasks require recalling prior conversation sessions (e.g., multi-turn dialogue memory), the session transcripts are written directly into $\mathcal{K}$ without any model call, since these transcripts are the source material.

\subsection{Feedback-Conditioned Skill Evolution}
\label{sec:skills}

The system must convert accumulated logs into reusable skills at the right granularity.
A skill that is too specific overfits to individual examples, while a skill that is too broad loses the task-relevant structure that makes it useful.
SkillWeave addresses this through a two-level grouping (clusters, then topics) followed by generalization.

\paragraph{Incremental clustering.}
Each log $l$ is encoded into a dense vector $\mathbf{v}_l$ using a sentence embedding model.
For the first batch, Ward's hierarchical clustering~\citep{müllner2011modernhierarchicalagglomerativeclustering} groups vectors into clusters, with the number of clusters determined by a distance threshold $\tau = \sqrt{2(1 - \theta)}$, where $\theta$ is a cosine similarity parameter.
For subsequent batches, each new vector $\mathbf{v}_l$ is assigned to the cluster whose centroid is nearest, provided the distance is below $\tau$; otherwise a new cluster is opened.
The embedding is computed over the concatenated raw log text.

\paragraph{Adaptive topic extraction.}
A cluster may group logs that share a broad domain but differ in genre or intent.
To determine the appropriate number of topics per cluster, the system computes the average pairwise cosine similarity $\bar{\sigma}$ among the cluster's member vectors.
When $\bar{\sigma}$ exceeds a threshold $\sigma_{\text{high}}$, the cluster is treated as homogeneous and assigned a single topic.
When $\bar{\sigma}$ falls below $\sigma_{\text{high}}$, an LLM reads the dialog summaries in the cluster and partitions them into up to $k_{\max}$ finer topics, assigning each case to exactly one topic.

\paragraph{Skill generation and update.}
Each topic $p$ that has accumulated at least $n_{\min}$ cases receives a skill.
The LLM reads all cases assigned to $p$, including queries, responses, and feedback, and generalizes them into a skill document containing:
a task description $d_s$, a methodology body $m_s$ with recommended procedures,
negative triggers $\bar{t}_s$ specifying when the skill should be avoided,
and knowledge-retrieval directives $r_s$ indicating whether the agent should query $\mathcal{K}$ when executing this skill.

When new cases arrive for an existing topic in later batches, the skill is \emph{rewritten} from all accumulated cases for that topic, incorporating both old and new evidence.
This ensures that skills improve as more interactions become available.
Since all skill components ($d_s$, $m_s$, $\bar{t}_s$, $r_s$) are generated together, the retrieval interface co-evolves with the skill content: each rewrite updates the description and negative triggers that govern how the skill is retrieved and selected at inference time.

\paragraph{Length calibration.}
We observe that once skills are loaded, the model's output length often drifts away from that of the base model, typically producing redundant responses.
Since appropriate length differs by task type, each skill stores length percentiles $\ell_s = (p_{75}, p_{90})$ over the training responses of its topic, recomputed whenever the skill is rewritten.
At inference, a response longer than the matched skill's $p_{90}$ is compressed to about $p_{75}$ characters by a follow-up LLM call, unless the query explicitly asks for a longer output.

\subsection{Inference with Skills and Knowledge}
\label{sec:inference}

At deployment time, $\mathcal{S}$ and $\mathcal{K}$ are frozen.
SkillWeave follows the standard way agents read skills, known as progressive disclosure~\citep{anthropic2025agentskills}.
The model first sees only a short catalog entry for each candidate skill, reads the descriptions, and decides which skills to expand; only the expanded skills load their full methodology body $m_s$ into context.
Our addition is to put the negative triggers into this catalog.

Given a new query, the system retrieves the top-$k$ ($k{=}5$) catalog entries via BM25 and presents them in the agent's system prompt.
Each entry contains the skill name, the description $d_s$, and an ``Avoid when'' summary derived from $\bar{t}_s$.
Retrieval by similarity alone can surface skills that share vocabulary with the query but require different treatment, so the negative triggers let the model reject such skills before expanding them.
They act as soft guidance: the model itself judges whether the current task falls under an exclusion condition.
To keep negative-trigger vocabulary from pulling in irrelevant skills, BM25 scoring ignores the negative-trigger text.

The agent selects which skills to expand through a tool call, and each expanded skill's methodology guides how the agent structures its response.
If $r_s$ directs knowledge retrieval---or for session-corpus tasks whose source transcripts are stored in $\mathcal{K}$ (\S\ref{sec:knowledge})---the agent queries $\mathcal{K}$ with task-relevant terms, and the returned entries provide factual support.
After the response is generated, the length calibration mechanism (\S\ref{sec:skills}) checks whether the response exceeds the matched skill's $p_{90}$ threshold and compresses it if necessary.
Skills and knowledge play complementary roles: skills provide procedural guidance on how to execute a task type, while knowledge entries supply the domain facts that the procedure may require.

\section{Experimental Setup}
\label{sec:setup}

\paragraph{Benchmarks and metrics.}
We evaluate on MemoryBench~\citep{ai2025memorybenchbenchmarkmemorycontinual}, a benchmark for continual learning from user feedback logs, in which a user simulator provides feedback on the model's own responses to training queries and the evolved system is evaluated on held-out test queries.
It covers three domains.
\textbf{Legal} contains 5 sub-benchmarks covering judicial opinion generation, legal QA, summarization, and legal writing (241 test items).
\textbf{Academic\,\&\,Knowledge} contains 6 sub-benchmarks spanning academic QA, idea generation, constrained generation, and academic writing (244 test items).
\textbf{Open-Domain} contains 8 sub-benchmarks including multi-turn dialogue memory (e.g., Locomo~\citep{maharana-etal-2024-evaluating}), creative writing, and factual recall (334 test items).
Each sub-benchmark keeps its original metric, and we report the official domain score obtained by min-max normalization (Appendix~\ref{app:memorybench}).
Avg.\ is the unweighted mean of the three domains.
We additionally evaluate on ExpertLongBench~\citep{ruan2025expertlongbenchbenchmarkinglanguagemodels}, 120 long-document tasks scored by raw rubric F1 under the CLEAR protocol; evaluation details for both benchmarks are in Appendix~\ref{app:memorybench}.
Significance is assessed by a two-sided paired $t$-test on per-item scores ($^{**}$: $p < 0.05$ relative to SkillWeave).

\paragraph{Backbone models.}
The methods are tested on three LLMs: DeepSeek-V4-Flash~\citep{deepseekflash}, Qwen3.5-27B~\citep{qwen3.5}, and Gemini-3.7-Flash~\citep{geminiflash}.
They are used both for accumulation-phase LLM calls and for inference-phase response generation.
For tasks requiring an LLM judge, primary evaluation uses DeepSeek-V4-Pro, a larger model that shares a model family only with DeepSeek-V4-Flash.
To verify that findings do not depend on the preferences of a single judge family, we additionally re-score saved predictions with a cross-provider judge (\texttt{gpt-6-luna}~\citep{gpt6luna}) and evaluate purely deterministic subsets (Appendix~\ref{app:judge}).

\paragraph{Baselines.}
We compare against baselines spanning four categories.
\textit{No memory}: \textbf{Base} answers each query with the frozen backbone alone, serving as the lower bound.
\textit{Retrieval-augmented}: \textbf{RAG-BM25}~\citep{bm25} retrieves user logs via BM25, testing whether raw log retrieval suffices.
\textit{Memory methods}: \textbf{LightMem}~\citep{lightmem} maintains a lightweight indexed memory store; \textbf{SimpleMem}~\citep{simplemem} incrementally updates structured summaries from conversation logs; \textbf{A-Mem}~\citep{amem} uses an agentic architecture that autonomously decides what to memorize.
\textit{Skill-evolution methods}: \textbf{AutoSkill}~\citep{yang2026autoskillexperiencedrivenlifelonglearning} extracts and maintains skill documents from experiences; \textbf{MemSkill}~\citep{memskill} learns memory-operation skills via downstream task rewards; \textbf{SkillOpt}~\citep{skillopt} optimizes skill documents through scored trajectories and validation-set acceptance.
The last three methods are not evaluated on Gemini-3.7-Flash since their build cost or wall-clock time are prohibitive (Table~\ref{tab:wallclock}, Figure~\ref{fig:cost}).

\paragraph{Training protocol.}
We strictly follow the MemoryBench setting, including its training/test splits and on-policy log generation.
The backbone answers each training query, and Qwen3-32B~\citep{yang2025qwen3technicalreport} acts as the user simulator, giving feedback based on the response and benchmark-provided reference material (e.g., rubric checklists or reference answers).
This material is never exposed to any method, and every method learns only from the dialog text (query, response, and feedback).
SkillWeave additionally grounds its knowledge entries in English\footnote{\url{https://huggingface.co/datasets/wikimedia/wikipedia}} and Chinese\footnote{\url{https://huggingface.co/datasets/fjcanyue/wikipedia-zh-cn}} Wikipedia dumps.
All methods share the same backbone, test set, judge, and per-call generation limit (max\_tokens\,=\,4096), and SkillWeave uses batches of $b{=}50$ with one hyperparameter set for all domains (Appendix~\ref{app:hyperparams}).

\paragraph{Baseline adaptation.}
MemSkill and SkillOpt are originally designed for settings with task-success rewards or validation scores.
In our evaluation, MemSkill uses a frozen pretrained controller to ingest dialog text into its memory bank; no reward or gradient signal is used at adaptation time.
SkillOpt iteratively revises its skill document, using an LLM judge that scores candidate documents against the recorded user feedback, and accepts a revision only if it improves on a held-out validation split of the training logs.
Neither method accesses reference answers or external reward signals.

\paragraph{Retrieval budget.}
All retrieval-based baselines inject the top-5 retrieved items per query (training-log passages for RAG-BM25, memory entries for LightMem, SimpleMem, A-Mem, and MemSkill), following the MemoryBench default.
AutoSkill injects its top-1 skill, and SkillOpt injects its single optimized skill document, following their original designs.
SkillWeave retrieves the top-5 skill catalog entries and, when a skill or session-corpus task requests knowledge, the top-5 knowledge entries.

\section{Results}
\label{sec:results}

\subsection{Main Results}

Table~\ref{tab:main} reports results on all three backbones.
SkillWeave achieves the highest MemoryBench average on every backbone, with significant gains on most domains, while SimpleMem is the strongest baseline and ranks second in average throughout.
Raw log retrieval (RAG-BM25) trails all memory and skill methods on most domains, most clearly on Academic\,\&\,Knowledge, indicating that unprocessed logs add noise that offsets the benefit of relevant examples.
Skill-evolution baselines do not consistently beat memory methods, and AutoSkill falls well below Base on Qwen3.5-27B, suggesting that extracting skills without accumulating knowledge does not fully exploit feedback logs and can be sensitive to the backbone.

The gains of SkillWeave are largest on Legal and Open-Domain.
Legal tasks need both procedural conventions (e.g., judicial opinion structure) and facts (e.g., statutory provisions), which the joint skill and knowledge stores supply, and the diverse Open-Domain sub-tasks (dialogue memory, creative writing, factual recall) benefit from adaptive clustering producing skills tailored to each task type.
The margin is smaller on Academic\,\&\,Knowledge, likely because its more uniform tasks let simpler memory mechanisms capture much of the useful pattern.

On ExpertLongBench, SkillWeave improves over Base on every backbone ($+$2.1, $+$12.9, and $+$1.3 points on DS-V4-Flash, Qwen3.5-27B, and Gemini-Flash), ranks first on DS-V4-Flash, and stays within 0.5 points of the best method (LightMem) on the other two.
The margins over baselines are smaller than on MemoryBench because these tasks are limited mainly by reading and extracting from a single long document, where reusable procedures and accumulated facts help less than on tasks that depend on procedural conventions or domain knowledge.
The large gain on Qwen3.5-27B comes mostly from fixing its weak base behavior on this format, which the learned skills correct.

\begin{table}[t]
\caption{Main results on MemoryBench and ExpertLongBench ($\times 100$).
MemoryBench domains use the official min-max normalized score (Appendix~\ref{app:memorybench}), and Avg.\ is the unweighted mean of the three MemoryBench domains; ExpertLongBench is raw rubric F1 (not normalized).
$^{**}$: $p < 0.05$ vs.\ SkillWeave (paired $t$-test).
\textbf{Bold}: best (ties both bolded); \underline{underline}: second best per column within each model.
Judge: DeepSeek-V4-Pro for all evaluations.}
\label{tab:main}
\centering
\resizebox{\textwidth}{!}{\footnotesize
\begin{tabular}{lll cccc c}
\toprule
\multirow{2}{*}{\textbf{Model}} & \multirow{2}{*}{\textbf{Type}} & \multirow{2}{*}{\textbf{Method}} & \multicolumn{4}{c}{\textbf{MemoryBench}} & \multirow{2}{*}{\textbf{ExpertLongBench}} \\
\cmidrule(lr){4-7}
& & & \textbf{Legal} & \textbf{Acad.\,\&\,Know.} & \textbf{Open-Domain} & \textbf{Avg.} & \\
\midrule
\multirow{9}{*}{\textbf{DS-V4-Flash}}
&  & Base & 39.5\starmark & 66.8\starmark & 64.7\starmark & 57.0\starmark & 46.2 \\
&  & RAG-BM25 & 38.6\starmark & 47.3\starmark & 53.8\starmark & 46.6\starmark & 43.9\starmark \\
\cmidrule(l){2-8}
& \multirow{3}{*}{Memory} & LightMem & 44.7\starmark & 66.1\starmark & 59.6\starmark & 56.8\starmark & \underline{48.0} \\
& & SimpleMem & 42.7\starmark & \underline{68.7} & \underline{68.5}\starmark & \underline{60.0}\starmark & 45.9 \\
& & A-Mem & \underline{45.5}\starmark & 67.1\starmark & 58.7\starmark & 57.1\starmark & 47.6 \\
\cmidrule(l){2-8}
& \multirow{3}{*}{Skill-Evo.} & AutoSkill & 41.5\starmark & 67.1 & 63.0\starmark & 57.2\starmark & 45.3\starmark \\
& & MemSkill & 41.0\starmark & 64.6\starmark & 62.9\starmark & 56.2\starmark & 47.1 \\
& & SkillOpt & 41.9\starmark & 67.9 & 58.8\starmark & 56.2\starmark & 46.0 \\
\cmidrule(l){2-8}
& Co-Evo. & SkillWeave & \textbf{50.1} & \textbf{68.8} & \textbf{74.6} & \textbf{64.5} & \textbf{48.3} \\
\midrule
\multirow{9}{*}{\textbf{Qwen3.5-27B}}
&  & Base & 40.1\starmark & 65.1 & 64.2\starmark & 56.5\starmark & 33.4\starmark \\
&  & RAG-BM25 & 39.4\starmark & 55.6\starmark & 58.2\starmark & 51.1\starmark & 44.5 \\
\cmidrule(l){2-8}
& \multirow{3}{*}{Memory} & LightMem & 44.6\starmark & 61.7\starmark & 56.6\starmark & 54.3\starmark & \textbf{46.8} \\
& & SimpleMem & \underline{47.7}\starmark & 65.3 & \underline{68.4} & \underline{60.5}\starmark & 45.5 \\
& & A-Mem & 43.8\starmark & 64.8 & 66.3 & 58.3\starmark & 42.7\starmark \\
\cmidrule(l){2-8}
& \multirow{3}{*}{Skill-Evo.} & AutoSkill & 34.1\starmark & 47.7\starmark & 60.0\starmark & 47.3\starmark & 35.7\starmark \\
& & MemSkill & 40.4\starmark & 59.7\starmark & 64.0\starmark & 54.7\starmark & 45.8 \\
& & SkillOpt & 42.4\starmark & \underline{65.4} & 62.1\starmark & 56.6\starmark & 40.3\starmark \\
\cmidrule(l){2-8}
& Co-Evo. & SkillWeave & \textbf{52.7} & \textbf{66.1} & \textbf{73.0} & \textbf{63.9} & \underline{46.3} \\
\midrule
\multirow{6}{*}{\textbf{Gemini-Flash}}
&  & Base & 52.9\starmark & 66.1\starmark & 66.1\starmark & 61.7\starmark & 48.4 \\
&  & RAG-BM25 & 50.8\starmark & 44.6\starmark & 56.0\starmark & 50.5\starmark & 48.2 \\
\cmidrule(l){2-8}
& \multirow{3}{*}{Memory} & LightMem & 58.2\starmark & 65.3\starmark & 63.2\starmark & 62.2\starmark & \textbf{49.7} \\
& & SimpleMem & 56.9\starmark & \underline{66.8}\starmark & \underline{71.5} & \underline{65.1}\starmark & 48.1 \\
& & A-Mem & \underline{59.1}\starmark & 66.2\starmark & 64.6\starmark & 63.3\starmark & \underline{49.5} \\
\cmidrule(l){2-8}
& Co-Evo. & SkillWeave & \textbf{61.9} & \textbf{68.3} & \textbf{77.0} & \textbf{69.0} & \textbf{49.7} \\
\bottomrule
\end{tabular}
}
\end{table}

\subsection{Ablation and Online Accumulation}

Table~\ref{tab:ablation} isolates component contributions on Legal.
To test the sparsity challenge (Section~\ref{sec:intro}), we disable clustering (\emph{w/o clustering}): every training log is processed on its own and may create, update, or delete a skill based on that single log.
Such a skill reflects only what one user remark happened to mention, so this variant keeps 36 skills from the 960 logs yet scores 2.2 points lower than 8 skills written from clusters of related logs.
Forcing each cluster into a single topic (\emph{Single topic}) keeps 8 skills but blurs their task boundaries and costs 5.1, the largest training-stage drop.
Skill granularity thus matters more than quantity.
Removing the knowledge base (\emph{w/o KB}, $-$2.9) shows that skills alone cannot supply domain facts such as statutory provisions.
At inference, with the same skill library, disabling length calibration (\emph{w/o length stats}, $-$3.2) lets the model over-generate on tasks that need concise answers, and hiding negative triggers from the catalog (\emph{w/o neg.\ triggers}, $-$2.3) leads the model to misapply skills to neighboring task types.
The hard variant (\emph{Hard neg.\ filter}) instead applies negative triggers as a retrieval rule: a skill is dropped from the catalog whenever any of its trigger clauses shares a word with the query, before the model sees it.
This is the most harmful change ($-$6.9), because word overlap alone discards many applicable skills, whereas soft guidance lets the model judge whether an exclusion condition really applies.

The remaining variants change the sources of feedback and knowledge.
In \emph{Qwen3-32B feedback}, Qwen3-32B generates feedback without the benchmark's reference material, yielding pseudo-feedback.
SkillWeave still improves over Base (47.7 vs.\ 39.5) and over every DS-V4-Flash baseline on Legal in Table~\ref{tab:main}, so the framework itself is beneficial even with weaker feedback.
It remains below training on the official MemoryBench simulator (50.1), whose feedback was validated by human annotators to resemble real users (Appendix~\ref{app:memorybench}), showing that realistic user feedback brings further gains.
Retrieving raw Wikipedia at inference instead of the private knowledge base (\emph{w/o KB, Wiki at inf.}) recovers only part of its gain (48.6 vs.\ 47.1 without knowledge and 50.1 with it), and BM25 over both logs and Wikipedia (\emph{BM25 (logs + Wiki)}) reaches only 44.9 (vs.\ 38.6 for log-only RAG-BM25) despite having the same raw material as SkillWeave.
Organizing feedback into skills and gap-targeted knowledge entries therefore matters beyond the information itself.

\begin{figure}[t]
\begin{minipage}[t]{0.53\textwidth}
\centering
\captionof{table}{Ablation on Legal (DS-V4-Flash). Stage: whether the variant changes training (accumulation) or only inference.}
\label{tab:ablation}
\vspace{2pt}
\footnotesize
\setlength{\tabcolsep}{3pt}
\begin{tabular}{llccc}
\toprule
\textbf{Stage} & \textbf{Variant} & \textbf{Score} & \textbf{$\Delta$} & \textbf{\#Skills} \\
\midrule
\textbf{--} & BM25 (logs + Wiki) & 44.9 & $-$5.2 & -- \\
\textbf{--} & SkillWeave & 50.1 & -- & 8 \\
\midrule
\multirow{5}{*}{\textbf{Train}} & w/o KB & 47.1 & $-$2.9 & 10 \\
& w/o clustering & 47.8 & $-$2.2 & 36 \\
& Single topic & 45.0 & $-$5.1 & 8 \\
& Qwen3-32B feedback & 47.7 & $-$2.3 & 5 \\
& w/o KB, Wiki at inf. & 48.6 & $-$1.4 & 10 \\
\midrule
\multirow{3}{*}{\textbf{Inf.}} & w/o length stats & 46.9 & $-$3.2 & 8 \\
& w/o neg.\ triggers & 47.8 & $-$2.3 & 8 \\
& Hard neg.\ filter & 43.1 & $-$6.9 & 8 \\
\bottomrule
\end{tabular}
\end{minipage}
\hfill
\begin{minipage}[t]{0.43\textwidth}
\centering
\captionof{table}{Wall-clock time on Legal (960 train, 241 test).}
\label{tab:wallclock}
\vspace{2pt}
\footnotesize
\begin{tabular}{lcc}
\toprule
\textbf{Method} & \textbf{Build} & \textbf{Predict} \\
\midrule
SkillWeave & 2.3\,h & 0.4\,h \\
Base & 0.0\,h & 0.1\,h \\
RAG-BM25 & 0.0\,h & 1.2\,h \\
LightMem & 0.2\,h & 0.9\,h \\
SimpleMem & 0.6\,h & 3.1\,h \\
A-Mem & 0.1\,h & 1.6\,h \\
AutoSkill & 32.8\,h & 2.9\,h \\
MemSkill & 10.6\,h & 2.4\,h \\
SkillOpt & 7.9\,h & 1.4\,h \\
\bottomrule
\end{tabular}
\end{minipage}
\end{figure}

\begin{figure}[t]
    \centering
    \includegraphics[width=0.9\textwidth]{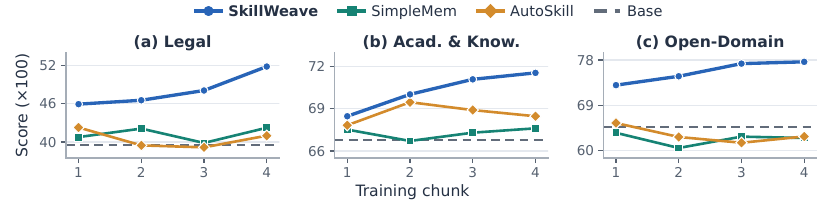}
    \caption{Online accumulation on DeepSeek-V4-Flash.
    Training logs arrive in four sequential chunks.
    SkillWeave improves steadily, while the others remain flat or degrade.
    Dashed: Base baseline.}
    \label{fig:online}
\end{figure}

In the online setting (Figure~\ref{fig:online}), each domain's training logs are randomly split into four chunks.
After each chunk, the backbone re-answers its queries with the current skill library, the simulated user gives feedback, and the resulting on-policy logs update the skill library and knowledge base before evaluation on the full test set.
Under the same protocol, SkillWeave improves steadily in all three domains, while SimpleMem and AutoSkill remain flat or degrade, suggesting that their memories benefit less from incremental data.
After the last chunk, online SkillWeave also surpasses its offline result in Table~\ref{tab:main}, which uses the same training queries (Legal 51.8 vs.\ 50.1, Academic\,\&\,Knowledge 71.6 vs.\ 68.8, Open-Domain 77.7 vs.\ 74.6).
Offline logs are all collected from the base model, so their feedback only describes the base model's errors.
Online, each chunk is answered with the skills learned so far, and the feedback therefore targets the mistakes that remain after those skills are applied, giving the next update more useful information.

The appendices provide comprehensive supplementary analyses.
Appendix~\ref{app:subbenchmarks} reports per-sub-benchmark results across all 19 MemoryBench datasets alongside deterministic-subset and cross-provider judge checks (Appendix~\ref{app:judge}).
Appendix~\ref{app:controls} presents controlled component attributions---including system-prompt controls (57.2 vs.\ 57.0 for Base, Appendix~\ref{app:sysprompt}), length calibration, co-evolving negative triggers, shared frozen knowledge bases, and budget-matched grouping---as well as cross-backbone skill transfer (average drops of 0.4 and 1.0 points, Appendix~\ref{app:transfer}) and five-run retrain variability (SkillWeave $63.6 \pm 0.9$, with 95\% confidence intervals excluding zero against every baseline, Appendix~\ref{app:retrain}).
Appendix~\ref{app:context_cost} further breaks down Open-Domain context budgets and SkillOpt accumulation calls.

\subsection{Cost Analysis}

\begin{figure}[t]
    \centering
    \includegraphics[width=0.9\textwidth]{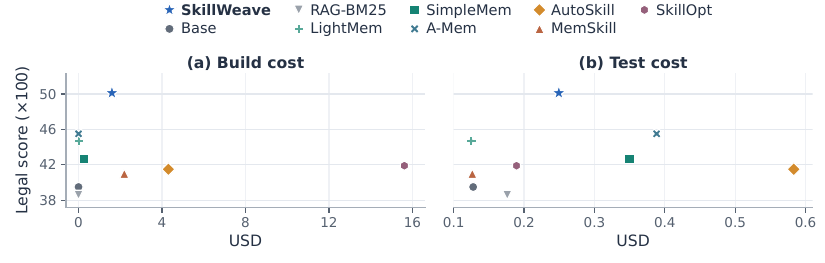}
    \caption{Cost-performance tradeoff on Legal (DeepSeek-V4-Flash, 960 training logs, 241 test cases).
    Left: build cost. Right: test inference cost. Colors and markers identify methods.}
    \label{fig:cost}
\end{figure}

Figure~\ref{fig:cost} and Table~\ref{tab:wallclock} report cost and wall-clock time on Legal.
Costs use \$0.14/M input and \$0.28/M output; wall-clock times use Qwen3.5-27B served by vLLM~\citep{vllm} on $8\times$ NVIDIA H20 GPUs. 1) \textbf{Build:}
Skill-evolution baselines incur high build overhead from sequential per-log updates or repeated validation gating.
Specifically, AutoSkill updates its library log by log (32.8 hours), whereas SkillOpt follows its default batched rollout and reflection schedule yet requires 19,437 calls (\$15.61, 7.9 hours), 80.3\% of which evaluate candidate revisions across a 200-item validation split (Appendix~\ref{app:context_cost}).
SkillWeave processes 50 logs per batch, reflecting on them in parallel and writing one skill per topic, so it builds in \$1.60 and 2.3 hours, the cheapest and fastest among skill-based methods.
Memory methods build more cheaply (at most \$0.28 and 0.6 hours) but score at least 4.6 points lower.
2) \textbf{Test:}
SkillWeave's test cost (\$0.25) is below SimpleMem, A-Mem, and AutoSkill (\$0.35 to \$0.58), and its test time (0.4 hours) is the shortest after Base.
In total, it reaches the best score at \$1.85, versus \$4.89 for AutoSkill and \$15.80 for SkillOpt.

\section{Conclusion}
\label{sec:conclusion}

We presented SkillWeave, a framework that learns from conversational feedback logs alone by jointly evolving a skill library, an evidence-grounded knowledge base, and the applicability conditions of each skill.
By aggregating sparse feedback into task topics and storing when a skill does not apply alongside its procedure, SkillWeave absorbs the procedural, factual, and applicability signals mixed within feedback, and outperforms memory and skill-evolution methods across three LLMs.

Several directions remain open.
The knowledge base grows through append-only accumulation; incorporating update and deduplication mechanisms could improve its quality over longer deployment horizons.
Exploring how skills accumulated on one backbone model transfer to other models is an additional opportunity, for which our preliminary cross-backbone experiments (Appendix~\ref{app:transfer}) provide initial evidence.

\section*{AI Use Statement}

In this work, we used generative AI tools to assist in implementing methods (refining code). We have not used generative AI tools for the other required-disclosure tasks: developing theoretical models or conceptual frameworks, proposing or refining hypotheses, designing the research methodology or experiments, translation, cleaning or reformatting datasets, or interpreting results; generating synthetic datasets, formulating mathematical claims, writing proofs, and qualitative and thematic data analysis are not applicable to this work. The model-generated responses, simulated user feedback, and LLM-judge scores in our experiments (Section~\ref{sec:setup}, Appendix~\ref{app:memorybench}) are the subject of the research, as part of the experimental method, rather than AI assistance in conducting it. Additionally, we used generative AI tools to suggest a structure for the paper and to edit the paper to improve readability. We have reviewed all AI-assisted work: AI-assisted code was reviewed and tested by the authors, the suggested structure was revised and finalized by the authors, and edited text was checked against the original intent. We take responsibility for the final content of this work, including text, claims or artifacts produced with the aid of generative AI.

\section*{Reproducibility Statement}

To ensure reproducibility, we release our implementation of SkillWeave, including skill and knowledge accumulation, inference, and evaluation scripts, at \url{https://github.com/bebr2/SkillWeave}. The evaluation benchmarks (MemoryBench and ExpertLongBench) and the English and Chinese Wikipedia corpora are all publicly available, and the benchmarks come with official evaluation code. The experimental setup is given in Section~\ref{sec:setup}, the accumulation algorithm and hyperparameters in Appendix~\ref{app:algorithm} (Section~\ref{app:hyperparams}), the benchmark and evaluation details in Appendix~\ref{app:memorybench}, and all prompt templates in Appendix~\ref{app:prompts}. We hope these measures facilitate the replication of our results and support future work on learning from user feedback logs.

\bibliography{iclr2027_conference}
\bibliographystyle{iclr2027_conference}

\appendix

\section{Algorithm and Implementation Details}
\label{app:algorithm}

\subsection{Accumulation Algorithm}

Algorithm~\ref{alg:main} summarizes the batch-wise accumulation pipeline.

\begin{algorithm}[!htbp]
\caption{SkillWeave Batch-wise Accumulation}
\label{alg:main}
\begin{algorithmic}[1]
\REQUIRE Log stream $\mathcal{L}$, batch size $b$, reference corpus $\mathcal{C}$
\ENSURE Skill library $\mathcal{S}$, knowledge base $\mathcal{K}$
\STATE Initialize $\mathcal{S} \leftarrow \emptyset$, $\mathcal{K} \leftarrow \emptyset$, clusters $\leftarrow \emptyset$, topics $\leftarrow \emptyset$
\FOR{each batch $B_t$ of size $b$ from $\mathcal{L}$}
    \STATE \textit{// Step 1: Knowledge Accumulation}
    \FOR{each log $l \in B_t$ \textbf{in parallel}}
        \STATE passages $\leftarrow$ BM25($l$, $\mathcal{C}$, $k_{\text{kb}}$)
        \IF{passages $\neq \emptyset$}
            \STATE (flag, title, text) $\leftarrow$ LLM\_Reflect($l$, passages)
            \IF{flag = true}
                \STATE Append (title, text) to $\mathcal{K}$
            \ENDIF
        \ENDIF
    \ENDFOR
    \STATE \textit{// Step 2: Incremental Clustering}
    \FOR{each log $l \in B_t$}
        \STATE $\mathbf{v}_l \leftarrow$ Embed($l$)
        \STATE Assign $l$ to nearest cluster or open new cluster (threshold $\tau$)
    \ENDFOR
    \STATE \textit{// Step 3: Topic Extraction}
    \FOR{each cluster $c$ that received new logs}
        \STATE $k \leftarrow$ TopicCount($c$, $\sigma_{\text{high}}$, $k_{\max}$)
        \STATE Assign cases in $c$ to $k$ topics via LLM
    \ENDFOR
    \STATE \textit{// Step 4: Skill Generation}
    \FOR{each topic $p$ with $|\text{cases}(p)| \geq n_{\min}$}
        \STATE $s_p \leftarrow$ LLM\_GenerateSkill(all cases of $p$)
        \STATE Update $\mathcal{S}$ with $s_p$ (create or rewrite)
    \ENDFOR
\ENDFOR
\RETURN $\mathcal{S}$, $\mathcal{K}$
\end{algorithmic}
\end{algorithm}

\subsection{Hyperparameters}
\label{app:hyperparams}

Table~\ref{tab:hyperparams} lists all hyperparameters.
A single configuration is shared across all domains; the only domain-specific difference is that domains with session corpora (Open-Domain) use larger knowledge-base capacity to accommodate the injected transcripts.

\begin{table}[!htbp]
\caption{Hyperparameters used across all experiments.}
\label{tab:hyperparams}
\centering
\resizebox{0.7\textwidth}{!}{\footnotesize
\begin{tabular}{llc}
\toprule
\textbf{Group} & \textbf{Parameter} & \textbf{Value} \\
\midrule
\multirow{6}{*}{\textbf{Clustering \& Topics}}
& Similarity threshold $\theta$ & 0.15 \\
& Intra-cluster sim.\ threshold $\sigma_{\text{high}}$ & 0.7 \\
& Max topics per cluster $k_{\max}$ & 3 \\
& Min samples per topic $n_{\min}$ & 5 \\
& Batch size $b$ & 50 \\
& Embedding model & \href{https://huggingface.co/sentence-transformers/all-MiniLM-L6-v2}{\texttt{all-MiniLM-L6-v2}} \\
\midrule
\multirow{1}{*}{\textbf{Skill Library}}
& Max skills & 64 \\
\midrule
\multirow{3}{*}{\textbf{Retrieval}}
& Skill top-$k$ & 5 \\
& KB top-$k$ ($k_{\text{kb}}$) & 5 \\
& Retrieval backend & BM25 \\
\midrule
\multirow{2}{*}{\textbf{Knowledge Base}}
& Max entries & 512 (5000 for Open-Domain) \\
& Max entry chars & 2500 (12000 for Open-Domain) \\
\midrule
\multirow{3}{*}{\textbf{Inference}}
& Temperature & 0.1 \\
& Max tokens & 4096 \\
& Max tool rounds & 4 \\
\bottomrule
\end{tabular}
}
\end{table}

\section{Benchmark Details and Evaluation Protocols}
\label{app:memorybench}

\subsection{MemoryBench}

\paragraph{Benchmark.}
MemoryBench~\citep{ai2025memorybenchbenchmarkmemorycontinual} evaluates continual learning from user feedback logs.
The benchmark provides the training logs as the only learning signal and evaluates the evolved system on held-out test queries.
We use its three domain-level sets and follow the official training/test splits:
\textbf{Legal} (JuDGE~\citep{judge2025}; LexEval-Judge, LexEval-QA, and LexEval-Summarization~\citep{NEURIPS2024_2cb40fc0-lexeval}; WritingBench-Politics\&Law~\citep{wu2025writingbench}; 241 test items),
\textbf{Academic\,\&\,Knowledge} (HelloBench-Academic\&Knowledge-QA and -Writing~\citep{que2024hellobenchevaluatinglongtext}; IdeaBench~\citep{ideabench2024}; JRE-L~\citep{jiang-etal-2025-jre}; LimitGen-Syn~\citep{xu-etal-2025-llms-identify-limitgen}; WritingBench-Academic\&Engineering~\citep{wu2025writingbench}; 244 test items), and
\textbf{Open-Domain} (DialSim-BigBang, -Friends, and -TheOffice~\citep{kim2025dialsimrealtimesimulatorevaluating}; HelloBench-Creative\&Design~\citep{que2024hellobenchevaluatinglongtext}; Locomo~\citep{maharana-etal-2024-evaluating}; NFCats~\citep{nfcats}; WritingBench-Creative\&Design~\citep{wu2025writingbench}; WritingPrompts~\citep{fan-etal-2018-hierarchical-writingprompts}; 334 test items).

\paragraph{User simulator.}
Training logs are produced by MemoryBench's user simulator, and we use it exactly as released, with its prompts, model, and settings unchanged.
For every training query, the backbone's own response is shown to the simulator, which also sees the benchmark's reference material (e.g., rubric checklists or reference answers) and returns natural-language feedback; the resulting dialogs form the training logs.
The reference material only helps the simulator give targeted feedback and is never shown to any method.
The simulator's quality was verified by the MemoryBench authors: in A/B tests, human annotators could not distinguish its logs from real user logs~\citep{ai2025memorybenchbenchmarkmemorycontinual}.
Every other part of our evaluation, including data splits, metrics, normalization bounds, and judge prompts, likewise follows the official MemoryBench protocol.

\paragraph{Per-dataset metrics.}
Each sub-dataset is scored with its original metric.
Deterministic metrics include F1 (Locomo), accuracy (DialSim), Rouge-L~\citep{lin-2004-rouge} (LexEval), and METEOR~\citep{banerjee-lavie-2005-meteor} (WritingPrompts).
Open-ended datasets (e.g., HelloBench, WritingBench, NFCats, LimitGen-Syn) are scored by an LLM judge, and datasets with several criteria (e.g., IdeaBench, JuDGE) have the judge combine them into a single score.
All metrics and judge prompts follow the official MemoryBench protocol; we use DeepSeek-V4-Pro as the judge for every method.

\paragraph{Domain score.}
Because a domain mixes datasets whose metrics have different scales, MemoryBench first rescales each item score $x$ from dataset $d$ as $\tilde{x} = (x - \min_d)/(\max_d - \min_d)$, where $\min_d$ and $\max_d$ are the normalization bounds released with the official repository.
The domain score is the mean of $\tilde{x}$ over all test items in the domain, so each dataset contributes in proportion to its number of test items.
We report this score $\times 100$.
Scores are meaningful only for comparing methods within the same backbone and domain.
Significance tests are paired over the same normalized item scores.

\subsection{ExpertLongBench}
\label{app:expertbench}

ExpertLongBench~\citep{ruan2025expertlongbenchbenchmarkinglanguagemodels} consists of expert-level long-form generation tasks, each built around a long input document.
We use 480 training queries and 120 test items.
Training logs are generated on-policy with the same user simulator as for MemoryBench, and every method uses the same backbone, test set, and inference budget.
Evaluation follows the official CLEAR protocol.
For each item, rubric checklist items are extracted from both the model output and the reference, and an LLM judge (DeepSeek-V4-Pro) decides in both directions whether each item is semantically contained in the other text.
Rubric-level precision and recall are combined into F1, which we report as raw scores ($\times 100$) without min-max normalization.
Significance tests are paired over the same per-item F1 scores.

\section{Positioning Among Co-Evolution Frameworks}
\label{app:positioning}

Table~\ref{tab:positioning} compares SkillWeave alongside two concurrent co-evolution frameworks, MSCE~\citep{tang2026memoryskillsevidencegroundedcoevolution} and Mem$^2$Evolve~\citep{cheng2026mem2evolveselfevolvingagentscoevolutionary}, across five design dimensions.
Maintaining complementary stores, aggregating across multiple episodes before inducing procedures (such as MSCE's minimum episode threshold $n_{\min}$ or SkillOpt's minibatches), and tracking applicability boundaries are shared principles across recent self-evolving agent frameworks.

\input{tab/positioning_comparison}

The primary distinction lies in the feedback channel and update supervision.
MSCE evaluates multi-step tool environments using environment verifier rewards, and its textual-feedback variant invokes a coach model on verifier-flagged failed trajectories with access to internal traces, verifier outputs, and stored reflections before converting the diagnosis into a scalar return $R_i \in [-1, 1]$.
Similarly, Mem$^2$Evolve operates over online multi-step execution trajectories and filters updates through an LLM-judged binary success gate.
Since both frameworks assume online action and observation rollouts with trajectory-level success gating, their update loops target interactive tool environments rather than static conversational logs.

In offline user conversations, neither environment verifiers nor repeated trajectory rollouts are available.
More importantly, while scalar return compression effectively governs whether to promote or retire an existing policy, reducing free-form user remarks to a single number discards which specific domain fact was absent and how a procedure should be revised.
To learn directly from natural-language remarks without scalar gates, SkillWeave pairs evidence-grounded gap distillation against an external reference corpus, preventing unverified claims from entering long-term memory, with soft ``Avoid when'' catalog boundaries excluded from BM25 scoring so that the agent evaluates applicability boundaries in context.

\section{Detailed Results and Evaluation Reliability}
\label{app:subbenchmarks}

\subsection{Per-Sub-Benchmark Breakdown}

Tables~\ref{tab:subbench_legal}, \ref{tab:subbench_academic}, and~\ref{tab:subbench_opendomain} report the min-max normalized scores across all 19 MemoryBench sub-benchmarks for every evaluated method and backbone.

Improvements span multiple task formats rather than concentrating on dialogue-memory recall alone.
On Legal (Table~\ref{tab:subbench_legal}), none of the five sub-benchmarks involves multi-session dialogue history, and SkillWeave ranks first across all three backbones on LexEval-Judge, LexEval-QA, and LexEval-Summarization.
On Academic\,\&\,Knowledge (Table~\ref{tab:subbench_academic}), SkillWeave improves over Base across all three backbones on research ideation (IdeaBench) and scientific limitation identification (LimitGen-Syn), while ranking first on two of three backbones on academic writing (HelloBench-Academic\,\&\,Knowledge-Writing) and science journalism editing (JRE-L).
On Open-Domain (Table~\ref{tab:subbench_opendomain}), SkillWeave achieves large gains on all three DialSim multi-party dialogue benchmarks across every backbone and ranks first or second on Locomo, while maintaining strong scores on creative design and non-factoid QA.

\input{tab/subbench_legal}

\input{tab/subbench_academic}

\input{tab/subbench_opendomain}

\subsection{Evaluation Reliability and Cross-Provider Judge Analysis}
\label{app:judge}

\subsubsection{Deterministic Sub-Benchmark Coverage}

Of the 19 MemoryBench sub-benchmarks listed in Appendix~\ref{app:memorybench}, 8 use deterministic or exact-match metrics, specifically ROUGE-L on the three LexEval sets, F1 on Locomo, METEOR on WritingPrompts, and exact-match-first scoring on the three DialSim sets.
To isolate performance with zero LLM-judge involvement, Table~\ref{tab:deterministic_eval} evaluates the 5 purely deterministic sub-benchmarks (the three LexEval sets, Locomo, and WritingPrompts, totaling 250 test items of 50 items each).
Across all three backbones, SkillWeave surpasses every baseline, outperforming the strongest baseline SimpleMem by $+$8.3, $+$8.1, and $+$6.5 normalized points on DS-V4-Flash, Qwen3.5-27B, and Gemini-3.7-Flash ($p < 7 \times 10^{-5}$ on each via two-sided paired $t$-tests).

\input{tab/deterministic_eval}

\subsubsection{Cross-Provider Re-Evaluation with \texttt{gpt-6-luna}}

To verify that conclusions on open-ended tasks do not depend on single-provider judge bias, we re-scored all saved test predictions across MemoryBench and ExpertLongBench using an independent cross-provider judge, \texttt{gpt-6-luna}~\citep{gpt6luna}, with identical evaluation prompts, including CLEAR rubric extraction and bidirectional matching on ExpertLongBench.
Across two independent scoring passes on a stratified sample of 107 items, \texttt{gpt-6-luna} achieves a self-consistency Spearman correlation of $0.922$.

\input{tab/cross_judge_luna}

Table~\ref{tab:cross_judge_luna} compares SkillWeave against the strongest baseline per column under \texttt{gpt-6-luna}.
Although absolute scores shift downward under this stricter evaluator, SkillWeave ranks first on every MemoryBench domain across all three backbones, leading the best baseline in three-domain average by $+$7.8, $+$5.8, and $+$4.6 points on DS-V4-Flash, Qwen3.5-27B, and Gemini-3.7-Flash.
Method rankings across all nine evaluated systems also agree closely between DeepSeek-V4-Pro and \texttt{gpt-6-luna}, with Kendall's $\tau$ on Legal, Academic\,\&\,Knowledge, and Open-Domain reaching $0.83$, $0.70$, and $0.83$ on DS-V4-Flash and $1.00$, $0.94$, and $0.67$ on Qwen3.5-27B (all $p < 0.02$).
These results indicate that SkillWeave's gains hold consistently across deterministic metrics and independent judge families.

\section{Controlled Component Attribution and Robustness}
\label{app:controls}

\subsection{System Prompt Effect}
\label{app:sysprompt}

To test whether SkillWeave's gains come from its agent-style system prompt, we run an additional condition (Base + system prompt) that uses the full SkillWeave system prompt with an empty skill catalog and no knowledge base on DeepSeek-V4-Flash.

\begin{table}[!htbp]
\caption{System prompt control (DeepSeek-V4-Flash, $\times 100$).}
\label{tab:sysprompt}
\centering
\resizebox{0.75\textwidth}{!}{\footnotesize
\begin{tabular}{lcccc}
\toprule
\textbf{Method} & \textbf{Legal} & \textbf{Acad.\,\&\,Know.} & \textbf{Open-Domain} & \textbf{Avg.} \\
\midrule
SkillWeave & 50.1 & 68.8 & 74.6 & 64.5 \\
Base + system prompt & 43.6 & 65.8 & 62.2 & 57.2 \\
Base & 39.5 & 66.8 & 64.7 & 57.0 \\
\bottomrule
\end{tabular}
}
\end{table}

The system prompt alone leaves the domain average essentially unchanged relative to plain Base (57.2 vs.\ 57.0).
On Legal, the system prompt provides a moderate boost (+4.1), but on Open-Domain it is negative ($-$2.5) and on Academic\,\&\,Knowledge it is near zero.
SkillWeave significantly outperforms Base + system prompt on all three domains, confirming that the improvement originates from the evolved skills and knowledge.

\subsection{Response-Length Calibration Controls}

Prior studies on LLM evaluators document a verbosity bias that favors longer responses rather than penalizing them~\citep{zheng2023judgingllmasajudgemtbenchchatbot, dubois2025lengthcontrolledalpacaevalsimpleway}.
Consistent with this observation, comparing SkillWeave against \emph{w/o length stats} across sub-benchmarks confirms that LLM-judged subsets do not benefit from shorter outputs, indicating that calibration addresses output length drift on concise tasks after detailed skill documents are loaded into context.
Even without length calibration (46.9), SkillWeave surpasses all eight baselines on Legal in Table~\ref{tab:main}, and under the cross-provider judge \texttt{gpt-6-luna}~\citep{gpt6luna} both default SkillWeave (41.9) and its uncompacted variant (41.1) rank first ahead of the strongest baseline (33.4).

\input{tab/length_controls}

To separate per-skill adaptive percentiles from the potential self-refinement effect of an extra LLM revision pass, Table~\ref{tab:length_controls} evaluates four compression variants on DS-V4-Flash Legal alongside applying identical domain-level compaction (same revision prompt, explicit-length guards, and training $p_{75}$/$p_{90}$ thresholds) to four representative baselines.
Adding fixed compaction to Base, SimpleMem, A-Mem, and AutoSkill yields changes of $-$0.7 to 0.0 points, ruling out generic self-refinement from a second generation call.
Within SkillWeave, a single domain-wide threshold (\emph{Compress to a fixed length}, 45.6) fails to accommodate tasks spanning short case summaries and multi-thousand-character judicial opinions, while random thresholds (47.8) truncate long-form documents whenever a short target is drawn.
Unconditional compression (\emph{Always compress}, 49.4) degrades well-proportioned responses and forces every query through two sequential generation passes, doubling inference calls.
By contrast, per-skill adaptive percentiles trigger on only 14 of 241 test items (5.8\%), curbing extreme length outliers with minimal inference overhead.

\subsection{Co-Evolving Negative Triggers}

To isolate iteratively updated negative triggers from static applicability descriptions, Table~\ref{tab:neg_trigger_controls} evaluates retraining variants on DS-V4-Flash Legal in which negative triggers are frozen at their initial first-batch draft (while methodology bodies continue to be rewritten across batches) or omitted altogether during training, together with a cross-backbone \emph{Hard neg.\ filter} control on Qwen3.5-27B Legal.

\input{tab/neg_trigger_controls}

Displaying soft exclusions in the progressive-disclosure catalog prevents cross-genre misapplication, whereas hard lexical filtering discards relevant skills whenever trigger words overlap with the query, causing drops of $-$6.9 on DS-V4-Flash and $-$11.9 on Qwen3.5-27B.
Crucially, freezing exclusions at their initial first-batch text (48.0) recovers almost nothing over hiding exclusions at inference (47.8).
Since early batches contain only a small sample of each topic, iteratively refining negative triggers as broader task evidence arrives is necessary to establish sharp genre boundaries, consistent with the progression traced in Appendix~\ref{app:case}.

\subsection{Controlled Skill Comparison with a Shared Frozen Knowledge Base}

To isolate skill induction quality after equalizing factual access, Table~\ref{tab:autoskill_frozen_kb} compares AutoSkill, AutoSkill augmented with SkillWeave's exact frozen training knowledge base (\texttt{AS+KB}), and SkillWeave across all three MemoryBench domains on DS-V4-Flash.
\texttt{AS+KB} has zero access to held-out queries or references and retrieves the top-5 entries from the shared frozen KB via BM25 alongside its own skills (capped at 12,500 characters, averaging 2,298, 1,492, and 1,701 injected tokens per query on Legal, Academic\,\&\,Knowledge, and Open-Domain).

\input{tab/autoskill_frozen_kb}

Sharing the curated knowledge base improves AutoSkill on Legal from 41.5 to 46.1 (still trailing KB-free \emph{SkillWeave w/o KB} at 47.1), yet SkillWeave maintains a $+$5.5 average lead across domains ($+$3.9 on Legal and $+$11.3 on Open-Domain) at less than one-third of the total cost.
Two factors account for this gap.
First, SkillWeave induces procedures from full query, response, and feedback triples rather than from user queries alone.
Second, it invokes KB search selectively through skill directives rather than unconditionally prepending retrieved passages onto non-factual writing tasks.

\subsection{Capacity and Budget-Matched Grouping Controls}

Since \emph{w/o clustering} in Table~\ref{tab:ablation} produces 36 single-log skills compared with 8 topic skills in SkillWeave, Table~\ref{tab:grouping_controls} completes a $2\times 2$ study crossing semantic versus random grouping with explicit topic naming versus neutral identifiers on DS-V4-Flash Legal while holding training logs, feedback text, and the frozen KB identical.
In \emph{Random grouping + neutral IDs} (3 seeds), clustering and topic-extraction calls execute as normal within each batch ($b{=}50$) to match call budgets, after which newly assigned cases have their group labels randomly permuted across groups and receive neutral identifiers (\texttt{Group 1}, \texttt{Group 2}, \ldots) so mismatched titles do not mislead skill generation.
This protocol matches per-batch group-size distributions and $n_{\min}{=}5$ update opportunities (producing 7 to 9 final skills across 20 batches).
To isolate semantic grouping under the exact naming and retrieval pipeline of full SkillWeave, \emph{Random grouping + explicit topic names} replays the exact per-batch group-size and update schedule of the same three seeds over randomly permuted training logs (9, 7, and 9 skills across seeds), extracts an explicit topic name from each randomized group's own assigned cases via the standard topic-extraction prompt, and executes identical skill generation and BM25 catalog retrieval.
Finally, \emph{Semantic grouping + neutral IDs} (3 seeds) preserves semantic assignments while replacing extracted topic names with neutral identifiers.

\input{tab/grouping_controls}

Completing all four cells clarifies how semantic grouping and explicit naming interact.
Holding explicit naming and retrieval fixed, replacing semantic grouping with random grouping drops Legal performance by $-$4.1 points ($46.0 \pm 2.7$ vs.\ 50.1, $p{=}0.030$) and introduces large seed-to-seed variance ($\pm 2.7$, exceeding SkillWeave's retrain spread in Appendix~\ref{app:retrain}).
Notably, generating explicit names on mixed random groups scores lower than assigning neutral identifiers to the same three seeds ($46.0 \pm 2.7$ vs.\ $48.1 \pm 2.7$, paired across seeds $p{=}0.008$).
When each group mixes judicial opinions, short QA, and case summaries, the naming step produces broad catch-all labels (such as general legal document generation and case analysis) that match almost every query under BM25 (increasing skill expansion from 71.0\% of test items in semantic runs to 95.6\% (averaged across the three seeds)) and apply mixed instructions across incompatible genres.
Conversely, under coherent semantic grouping, replacing explicit topic names with neutral identifiers drops performance to $45.8 \pm 0.5$ ($p{=}0.004$), comparable to \emph{Single topic} (45.0).
Explicit topic naming is therefore beneficial specifically when paired with coherent semantic grouping, where extracted names accurately anchor distinct task genres during both skill generation and BM25 retrieval.

\subsection{Cross-Backbone Transfer}
\label{app:transfer}

To examine whether skills generalize across backbone models, we run transfer experiments where the skill library is trained on one backbone and used for inference on another.

\begin{table}[!htbp]
\caption{Cross-backbone skill transfer ($\times 100$). ``Own'' is the score when both training and inference use the same backbone.}
\label{tab:transfer}
\centering
\resizebox{0.85\textwidth}{!}{\footnotesize
\begin{tabular}{llcccc}
\toprule
\textbf{Skills from} & \textbf{Inference on} & \textbf{Legal} & \textbf{Acad.\,\&\,Know.} & \textbf{Open-Domain} & \textbf{$\Delta$ (avg.)} \\
\midrule
Qwen3.5-27B & DS-V4-Flash & 51.1 & 66.2 & 74.9 & $-$0.4 \\
(Own DS-V4-Flash) & & 50.1 & 68.8 & 74.6 & -- \\
\midrule
DS-V4-Flash & Qwen3.5-27B & 52.6 & 64.5 & 71.8 & $-$1.0 \\
(Own Qwen3.5-27B) & & 52.7 & 66.1 & 73.0 & -- \\
\bottomrule
\end{tabular}
}
\end{table}

Transferred skills retain most of the performance of native skills.
The average domain-level drop is small (0.4 points for Qwen$\to$DeepSeek and 1.0 points for DeepSeek$\to$Qwen), indicating that the procedural guidance captured by SkillWeave is largely model-agnostic.

\subsection{Retrain Variability}
\label{app:retrain}

To check that SkillWeave's advantage is not due to a favorable run, we repeat the full pipeline five times on DeepSeek-V4-Flash with the same configuration and training logs, and do the same for the main baselines (for Base, which has no training stage, only inference and judging are repeated).
Table~\ref{tab:retrain} reports the MemoryBench average (mean of the three domains) over the five runs.
SkillWeave reaches $63.6 \pm 0.9$, and its margin over every baseline stays positive, with 95\% confidence intervals that exclude zero.
The run-to-run spread of SkillWeave (0.9) is comparable to that of the baselines (0.6 to 1.5) and much smaller than its margins, so the gains in Table~\ref{tab:main} are not an artifact of retraining noise.

\begin{table}[!htbp]
\caption{Retrain variability on DeepSeek-V4-Flash (MemoryBench average, $\times 100$, five runs). $\Delta$: SkillWeave minus the method, with 95\% confidence intervals computed from the domain-averaged per-item paired standard error across the three MemoryBench domains (matching Section~\ref{sec:setup}).}
\label{tab:retrain}
\centering
{\footnotesize
\begin{tabular}{lccc}
\toprule
\textbf{Method} & \textbf{Mean $\pm$ Std} & \textbf{$\Delta$} & \textbf{$\Delta$ 95\% CI} \\
\midrule
SkillWeave & 63.6 $\pm$ 0.9 & -- & -- \\
\midrule
Base & 57.0 $\pm$ 0.6 & $+$6.6 & [$+$4.6, $+$8.6] \\
LightMem & 57.3 $\pm$ 1.2 & $+$6.3 & [$+$4.3, $+$8.3] \\
SimpleMem & 59.7 $\pm$ 1.5 & $+$3.9 & [$+$2.1, $+$5.8] \\
MemSkill & 55.9 $\pm$ 0.9 & $+$7.7 & [$+$5.9, $+$9.6] \\
SkillOpt & 56.4 $\pm$ 0.8 & $+$7.2 & [$+$5.3, $+$9.1] \\
\bottomrule
\end{tabular}
}
\end{table}

\section{Context-Budget and Accumulation-Cost Breakdown}
\label{app:context_cost}

\subsection{Open-Domain Sub-Task and Context-Budget Analysis}

To examine whether Open-Domain gains stem from injecting a larger retrieved context, Table~\ref{tab:opendomain_context} separates the four dialogue-memory sub-benchmarks (the three DialSim sets and Locomo, 101 items total) from the remaining four non-memory tasks (HelloBench-Creative\,\&\,Design, NFCats, WritingBench-Creative\,\&\,Design, and WritingPrompts, 233 items total) alongside median injected tokens per query on DS-V4-Flash.

\input{tab/opendomain_context}

Injected token volume alone does not drive accuracy.
RAG-BM25 (3,910 median tokens) and AutoSkill (5,985 median tokens) inject more corpus tokens on the four dialogue-memory tasks than SkillWeave (3,392 median KB tokens) yet score far lower, and on the remaining four non-memory tasks (233 items with zero transcript retrieval) SkillWeave still ranks first via learned procedural skills alone (84.4 vs.\ 82.8 for SimpleMem).
To test strict retrieval parity, we also cap cumulative KB retrieval per query in SkillWeave to SimpleMem's exact median budget (919 characters, corresponding to ${\sim}253$ median tokens).
Under this matched retrieval budget, SkillWeave achieves 41.2, 23.5, and 23.5 on the three DialSim sets and 42.4 on Locomo, still edging out SimpleMem on the four memory tasks (35.9 vs.\ 35.7 item-weighted mean) and maintaining a lead on Open-Domain overall (69.7 vs.\ 68.5).

\subsection{Breakdown of SkillOpt Accumulation Calls}

In Section~\ref{sec:results}, our SkillOpt baseline runs the original method's default batched schedule unchanged, using 4 epochs, rollout batch size 40, reflection minibatch size 8, and a 2:1 split of the 601 feedback-bearing Legal training logs into 401 training items and 200 validation items across 44 optimization steps.
Since no ground-truth scorer is available in conversational logs, evaluating a single rollout requires two LLM calls, namely one target-model response generation and one judge comparison against the recorded user feedback.
Holding out a validation split from training logs and scoring rollouts against recorded feedback are required by the oracle-free feedback setting, whereas setting both the optimizer and the judge to the tested backbone itself (matching SkillOpt's target-matched optimizer configuration) ensures that every method uses only the evaluated backbone during accumulation.

\input{tab/skillopt_calls}

Table~\ref{tab:skillopt_calls} accounts for all 19,437 accumulation calls on Legal.
Full-validation gating across candidate revisions accounts for 80.3\% of the total calls (15,600 calls).
Even if all 15,600 validation calls are excluded, SkillOpt's remaining training rollout and reflection calls (3,837) still exceed SkillWeave's entire accumulation phase (996 calls) by nearly fourfold.

\section{Prompt Templates}
\label{app:prompts}

This section lists the prompt templates used in SkillWeave's accumulation and inference pipelines.
All templates exist in both Chinese and English versions; the system selects the version matching the sample language.
We show the English versions below.

\subsection{Knowledge Reflection}
\label{app:prompt:knowledge}

\begin{tcolorbox}[breakable,colback=gray!8,colframe=gray!60,title=System Prompt: Knowledge Reflection]
\small
You build the private knowledge base.
Reflect only from the plain-text user log about factual knowledge the model may lack, and rewrite retrieved wiki snippets into reusable private knowledge entries.
Do not add an entry without reliable retrieved evidence.
Use English.
\end{tcolorbox}

\begin{tcolorbox}[breakable,colback=gray!8,colframe=gray!60,title=User Prompt: Reflection and Rewrite]
\small
Language: \{lang\}
\\ \hspace*{\fill} \\
Plain-text interaction log:\\
\{dialog\_text\}
\\ \hspace*{\fill} \\
Retrieved factual snippets:\\
\{retrieved\_docs\}
\\ \hspace*{\fill} \\
Decide whether to add private knowledge.
Use only facts supported by the retrieved snippets; do not invent facts.
Return JSON: \{``should\_add'': true/false, ``title'': ``...'', ``text'': ``rewritten knowledge entry''\}
\end{tcolorbox}

The model call uses temperature 0.1 and max\_tokens 2000.
Retrieved snippets are truncated to 10{,}000 characters before insertion.

\subsection{Topic Extraction}
\label{app:prompt:topic}

Each cluster is processed once per batch.

\begin{tcolorbox}[breakable,colback=gray!8,colframe=gray!60,title=User Prompt: Topic Extraction]
\small
Please analyze the following \{N\} similar cases and extract main topics.
\\ \hspace*{\fill} \\
Important notes:
\begin{itemize}
\item Decide how many topics to extract based on the actual characteristics of the cases (1 to \{k\}).
\item If the cases are similar, extract only 1 topic.
\item If the cases have clearly different subtypes, extract multiple topics (up to \{k\}).
\item Each topic must be a generalization of a task type or application scenario.
\item Each case belongs to exactly one topic.
\end{itemize}
Cases:\\
\{log\_summaries\}
\\ \hspace*{\fill} \\
Output JSON: \{``topics'': [\{``topic'': ``name'', ``description'': ``...'', ``case\_indices'': [0, 2, 5]\}, ...]\}
\end{tcolorbox}

\subsection{Skill Generation}
\label{app:prompt:skill}

Each topic with at least $n_{\min}$ cases is processed once.
The prompt includes 11 core principles; we show the key ones below.

\begin{tcolorbox}[breakable,colback=gray!8,colframe=gray!60,title=User Prompt: Skill Generation (abridged)]
\small
Generate a generalizable skill from the following similar training cases.
\\ \hspace*{\fill} \\
\textbf{Task Type}: \{topic\}\\
\textbf{Similar Cases}: \{similar\_cases\}
\\ \hspace*{\fill} \\
Core Principles:
\begin{enumerate}
\item Prefer generalizable skills that capture task patterns, quality preferences, and common failure modes.
\item Every skill must be Markdown with YAML frontmatter: name, description, negative\_triggers.
\item The description must clearly state when to use; negative\_triggers must state when not to use, especially neighboring genres.
\item Do not copy verbatim from specific samples; infer generalizable patterns.
\item Learn output format from the answer style of similar cases.
\item Extract conventional phrasings that genuinely recur in the cases.
\item If the task may need private factual knowledge, the methodology can instruct the agent to call search\_private\_kb.
\item Make length and structure conditional on task properties; never state an unconditional length requirement.
\end{enumerate}
Output the SKILL.md Markdown content directly (starting with ---), with complete YAML frontmatter and methodology body.
\end{tcolorbox}

\subsection{Inference System Prompt}
\label{app:prompt:inference}

\begin{tcolorbox}[breakable,colback=gray!8,colframe=gray!60,title=System Prompt: Inference Agent]
\small
You are a careful LLM-Agent.
First read the available skill name/description catalog.
When a skill's description matches the user's task type, goal, or domain, strongly consider loading it via the platform's standard tool mechanism.
\\ \hspace*{\fill} \\
Load a skill when its description indicates relevance to the current task: matching genre (QA, generation, analysis), domain (academic, legal, news), or method (extraction, summarization).
Even partial matches can be valuable.
\\ \hspace*{\fill} \\
However, if a catalog line contains ``Avoid when'' conditions and the current task falls under them, you MUST skip that skill.
\\ \hspace*{\fill} \\
Use the private knowledge base only when a loaded skill explicitly requires it and the task truly lacks private factual knowledge.
If the user already provided enough source material, use that material directly.
\\ \hspace*{\fill} \\
Available skill catalog (internal reference only):\\
\{skill\_catalog\}
\end{tcolorbox}

\section{Skill Evolution Case Study}
\label{app:case}

To illustrate how skills evolve as more interactions accumulate, we trace the \texttt{legal-essay-analysis} skill from the online experiment (Legal domain, DeepSeek-V4-Flash) across chunk~1 (240 training logs) and chunk~4 (960 cumulative logs).
Table~\ref{tab:skill_diff} summarizes the changes.

\begin{table}[!htbp]
\caption{Evolution of the \texttt{legal-essay-analysis} skill from chunk~1 to chunk~4.}
\label{tab:skill_diff}
\centering
\resizebox{\textwidth}{!}{\footnotesize
\begin{tabular}{l>{\raggedright\arraybackslash}p{6cm}>{\raggedright\arraybackslash}p{6cm}}
\toprule
\textbf{Component} & \textbf{Chunk 1 (18 cases)} & \textbf{Chunk 4 (58 cases)} \\
\midrule
\textbf{Description} & Analyze legal essay questions: case characterization, legal application, procedural issues. &
Answer legal essay questions: case analysis, opinion articulation, legal document drafting. Covers criminal, civil, administrative, and procedural law. \\
\midrule
\textbf{Negative triggers} &
(1) User only asks for a short answer \newline
(2) User asks for legal documents (indictments, judgments) \newline
(3) User asks for legal translation \newline
(4) User asks for legal consultation, not academic analysis &
(1) Rote recitation of legal provisions or definitions \newline
(2) Template teaching for legal document formats \newline
(3) Non-legal essay questions \newline
(4) Factual Q\&A (``what does Article X say'') \\
\midrule
\textbf{Length stats} & mean 2692, p75 3054, p90 3384 & mean 2115, p75 2489, p90 3002 \\
\midrule
\textbf{Methodology} & 11 sections: problem type classification (4 types), analysis framework, citation format, handling disputes, distinguishing similar crimes (4 specific pairs), domain phrasings, length control, handling user follow-ups, evidence evaluation, common mistakes, KB retrieval. &
7 sections: conclusion-first principle, layered argumentation structure, citation of legal provisions and principles, case-specific analysis, handling disputes and multiple opinions, criminal law specifics (concurrence, attempt, sentencing), language style and output format. \\
\bottomrule
\end{tabular}
}
\end{table}

The skill broadened its scope (from ``case characterization'' to multiple task types across all law branches), replaced all four negative triggers with more precise exclusion conditions, and restructured the methodology from a prescriptive 11-section checklist into a more concise 7-section argumentation guide.
The length statistics shifted downward as more diverse cases (including shorter tasks) entered the topic, lowering p75 from 3054 to 2489 characters.
These changes reflect the cumulative effect of 40 additional training cases: the system observed a wider range of legal essay tasks and generalized the skill accordingly.

\end{document}

%% file: math_commands.tex
\usepackage{amsmath,amsfonts,bm}

\def\eqref#1{equation~\ref{#1}}

\def\1{\bm{1}}

\DeclareMathAlphabet{\mathsfit}{\encodingdefault}{\sfdefault}{m}{sl}
\SetMathAlphabet{\mathsfit}{bold}{\encodingdefault}{\sfdefault}{bx}{n}



%% file: tab/positioning_comparison.tex
\begin{table}[!htbp]
\caption{Comparison of co-evolution frameworks across five design dimensions.}
\label{tab:positioning}
\centering
\resizebox{\textwidth}{!}{\footnotesize
\begin{tabular}{l>{\raggedright\arraybackslash}p{3.9cm}>{\raggedright\arraybackslash}p{3.9cm}>{\raggedright\arraybackslash}p{4.1cm}}
\toprule
\textbf{Dimension} & \textbf{MSCE} & \textbf{Mem$^2$Evolve} & \textbf{SkillWeave (Ours)} \\
\midrule
\textbf{Representations} & Three-level memory hierarchy (L1/L2/L3) and promoted skills & Specialized agents, synthesized code tools, and experiences & Task procedures with ``Avoid when'' triggers and factual KB \\
\midrule
\textbf{Feedback} & Environment verifier rewards (with optional coach diagnosis on failed traces) and step reflections & Multi-step execution trajectories without user text & Free-form user follow-up remarks in conversation logs \\
\midrule
\textbf{Success Signal} & Scalarized return $R_i \in [-1, 1]$ and gain gate & LLM-judged binary ($0/1$) trajectory success gate & None (content-routed, no scalar reward or gate) \\
\midrule
\textbf{Knowledge Source} & Internal agent trajectories & Model parameters and web search for tool code & Session logs and verified Wikipedia evidence \\
\midrule
\textbf{Update Coupling} & Bottom-up promotion from L1 to L2 skills and L3 environment priors & Stored experiences guide synthesis of new tools and agents & Per-batch factual gap distillation and topic skill rewrite \\
\bottomrule
\end{tabular}
}
\end{table}

%% file: tab/subbench_legal.tex
\begin{table}[!htbp]
\caption{Per-sub-benchmark min-max normalized scores ($\times 100$) on Legal. ``Domain'' is the official item-weighted mean across the 5 sub-benchmarks. \textbf{Bold}: best (ties both bolded); \underline{underline}: second best per column within each model.}
\label{tab:subbench_legal}
\centering
\resizebox{\textwidth}{!}{\footnotesize
\begin{tabular}{ll ccccc c}
\toprule
\multirow{2}{*}{\textbf{Model}} & \multirow{2}{*}{\textbf{Method}} & \textbf{JuDGE} & \textbf{LexEval-Judge} & \textbf{LexEval-QA} & \textbf{LexEval-Summ.} & \textbf{WB-Pol.\,\&\,Law} & \textbf{Domain} \\
& & ($n{=}50$) & ($n{=}50$) & ($n{=}50$) & ($n{=}50$) & ($n{=}41$) & ($n{=}241$) \\
\midrule
\multirow{9}{*}{\textbf{DS-V4-Flash}} & Base & 67.6 & 3.0 & 10.4 & 46.9 & 76.2 & 39.5 \\
 & RAG-BM25 & 66.7 & 1.7 & 17.3 & 44.0 & 68.9 & 38.6 \\
 & LightMem & \textbf{70.0} & \underline{8.5} & 24.6 & 44.5 & 82.6 & 44.7 \\
 & SimpleMem & 65.8 & 3.1 & 16.4 & \underline{48.3} & \underline{88.1} & 42.7 \\
 & A-Mem & 65.8 & 6.8 & \underline{25.7} & 48.0 & \textbf{89.0} & \underline{45.5} \\
 & AutoSkill & \underline{68.0} & 8.3 & 16.3 & 44.2 & 77.1 & 41.5 \\
 & MemSkill & 67.8 & 6.1 & 20.3 & 40.9 & 76.2 & 41.0 \\
 & SkillOpt & 67.1 & 1.5 & 21.2 & 47.8 & 78.7 & 41.9 \\
\cmidrule(l){2-8}
 & SkillWeave & 65.8 & \textbf{23.8} & \textbf{40.4} & \textbf{49.1} & 75.9 & \textbf{50.1} \\
\midrule
\multirow{9}{*}{\textbf{Qwen3.5-27B}} & Base & 68.9 & 5.4 & 16.2 & 41.4 & 75.0 & 40.1 \\
 & RAG-BM25 & \underline{69.1} & 1.7 & 15.3 & 43.4 & 73.8 & 39.4 \\
 & LightMem & 63.3 & 11.0 & 28.2 & 43.0 & 84.8 & 44.6 \\
 & SimpleMem & 65.3 & \underline{19.6} & 31.0 & 41.6 & \textbf{88.1} & \underline{47.7} \\
 & A-Mem & 64.9 & 11.2 & 21.0 & \underline{44.1} & \underline{85.1} & 43.8 \\
 & AutoSkill & 57.3 & 16.4 & \underline{34.5} & 29.2 & 32.6 & 34.1 \\
 & MemSkill & 66.9 & 4.2 & 26.8 & 40.0 & 69.5 & 40.4 \\
 & SkillOpt & \textbf{70.0} & 7.5 & 21.7 & 42.4 & 76.5 & 42.4 \\
\cmidrule(l){2-8}
 & SkillWeave & 68.0 & \textbf{26.0} & \textbf{54.6} & \textbf{46.7} & 71.6 & \textbf{52.7} \\
\midrule
\multirow{6}{*}{\textbf{Gemini-3.7-Flash}} & Base & 63.8 & 43.1 & 36.6 & 45.8 & \underline{80.5} & 52.9 \\
 & RAG-BM25 & \underline{67.6} & 39.7 & 36.2 & 39.8 & 75.0 & 50.8 \\
 & LightMem & 65.6 & 57.2 & \underline{46.6} & 47.3 & 78.0 & 58.2 \\
 & SimpleMem & \textbf{68.9} & 51.2 & 41.8 & 45.8 & \textbf{81.4} & 56.9 \\
 & A-Mem & 66.0 & \underline{64.2} & 42.3 & \underline{47.9} & 78.7 & \underline{59.1} \\
\cmidrule(l){2-8}
 & SkillWeave & 65.3 & \textbf{69.5} & \textbf{52.9} & \textbf{49.9} & 74.1 & \textbf{61.9} \\
\bottomrule
\end{tabular}
}
\end{table}

%% file: tab/subbench_academic.tex
\begin{table}[!htbp]
\caption{Per-sub-benchmark min-max normalized scores ($\times 100$) on Academic\,\&\,Knowledge. HB denotes HelloBench and WB denotes WritingBench. ``Domain'' is the official item-weighted mean across the 6 sub-benchmarks. \textbf{Bold}: best (ties both bolded); \underline{underline}: second best per column within each model.}
\label{tab:subbench_academic}
\centering
\resizebox{\textwidth}{!}{\footnotesize
\begin{tabular}{ll cccccc c}
\toprule
\multirow{2}{*}{\textbf{Model}} & \multirow{2}{*}{\textbf{Method}} & \textbf{HB-Acad.-QA} & \textbf{HB-Acad.-Wrt.} & \textbf{IdeaBench} & \textbf{JRE-L} & \textbf{LimitGen-Syn} & \textbf{WB-Acad.\,\&\,Eng.} & \textbf{Domain} \\
& & ($n{=}43$) & ($n{=}17$) & ($n{=}50$) & ($n{=}50$) & ($n{=}50$) & ($n{=}34$) & ($n{=}244$) \\
\midrule
\multirow{9}{*}{\textbf{DS-V4-Flash}} & Base & \underline{75.5} & 82.6 & 63.1 & \underline{93.8} & 24.8 & 75.4 & 66.8 \\
 & RAG-BM25 & 61.1 & 69.6 & 60.9 & 31.2 & 18.0 & 65.4 & 47.3 \\
 & LightMem & 68.9 & 82.9 & 58.0 & 90.8 & 26.4 & \textbf{88.2} & 66.1 \\
 & SimpleMem & 72.1 & 82.0 & 64.4 & 93.5 & 29.2 & 85.3 & \underline{68.7} \\
 & A-Mem & 69.5 & 79.6 & 64.2 & 87.5 & \textbf{32.0} & 83.5 & 67.1 \\
 & AutoSkill & \textbf{77.5} & \underline{85.9} & \textbf{67.8} & 93.5 & 11.2 & \underline{87.1} & 67.1 \\
 & MemSkill & 70.3 & 77.0 & 58.4 & 91.2 & 26.0 & 77.9 & 64.6 \\
 & SkillOpt & 73.8 & 83.7 & 62.9 & 92.8 & \underline{30.4} & 78.3 & 67.9 \\
\cmidrule(l){2-9}
 & SkillWeave & 72.0 & \textbf{87.1} & \underline{65.6} & \textbf{96.8} & 28.4 & 78.7 & \textbf{68.8} \\
\midrule
\multirow{9}{*}{\textbf{Qwen3.5-27B}} & Base & \textbf{74.5} & 78.6 & \underline{65.1} & 88.5 & 20.0 & 78.3 & 65.1 \\
 & RAG-BM25 & 65.6 & 68.2 & 63.3 & 64.8 & 12.4 & 75.4 & 55.6 \\
 & LightMem & 67.9 & 72.2 & 57.6 & 84.0 & 20.4 & 82.7 & 61.7 \\
 & SimpleMem & 71.8 & 77.1 & 62.4 & 87.5 & 21.2 & \underline{87.9} & 65.3 \\
 & A-Mem & 70.4 & 74.8 & 62.4 & \textbf{90.5} & 17.2 & \textbf{88.6} & 64.8 \\
 & AutoSkill & 26.9 & 52.0 & 47.6 & \underline{89.0} & 18.8 & 54.0 & 47.7 \\
 & MemSkill & 68.1 & 76.4 & 56.9 & 80.5 & 20.4 & 72.1 & 59.7 \\
 & SkillOpt & 70.6 & \underline{79.8} & 64.2 & 86.2 & \textbf{26.0} & 80.9 & \underline{65.4} \\
\cmidrule(l){2-9}
 & SkillWeave & \underline{72.2} & \textbf{84.3} & \textbf{66.9} & 88.2 & \underline{25.2} & 75.4 & \textbf{66.1} \\
\midrule
\multirow{6}{*}{\textbf{Gemini-3.7-Flash}} & Base & \underline{72.3} & \textbf{81.2} & 59.6 & 85.5 & 30.0 & \textbf{84.6} & 66.1 \\
 & RAG-BM25 & 58.2 & 73.1 & 57.1 & 32.8 & 8.8 & 64.7 & 44.6 \\
 & LightMem & 69.1 & 75.9 & 60.0 & 86.0 & 32.0 & 81.2 & 65.3 \\
 & SimpleMem & 71.3 & 71.5 & \underline{61.6} & \underline{88.0} & \underline{34.4} & \underline{83.1} & \underline{66.8} \\
 & A-Mem & 71.6 & 77.5 & \underline{61.6} & 87.0 & 32.0 & 80.5 & 66.2 \\
\cmidrule(l){2-9}
 & SkillWeave & \textbf{76.5} & \underline{78.5} & \textbf{62.9} & \textbf{89.8} & \textbf{34.8} & 78.3 & \textbf{68.3} \\
\bottomrule
\end{tabular}
}
\end{table}

%% file: tab/subbench_opendomain.tex
\begin{table}[!htbp]
\caption{Per-sub-benchmark min-max normalized scores ($\times 100$) on Open-Domain. DS denotes DialSim, HB denotes HelloBench, and WB denotes WritingBench. ``Domain'' is the official item-weighted mean across the 8 sub-benchmarks. \textbf{Bold}: best (ties both bolded); \underline{underline}: second best per column within each model.}
\label{tab:subbench_opendomain}
\centering
\resizebox{\textwidth}{!}{\footnotesize
\begin{tabular}{ll cccccccc c}
\toprule
\multirow{2}{*}{\textbf{Model}} & \multirow{2}{*}{\textbf{Method}} & \textbf{DS-BigBang} & \textbf{DS-Friends} & \textbf{DS-Office} & \textbf{HB-Creative} & \textbf{Locomo} & \textbf{NFCats} & \textbf{WB-Creative} & \textbf{WritingPrompts} & \textbf{Domain} \\
& & ($n{=}17$) & ($n{=}17$) & ($n{=}17$) & ($n{=}47$) & ($n{=}50$) & ($n{=}50$) & ($n{=}86$) & ($n{=}50$) & ($n{=}334$) \\
\midrule
\multirow{9}{*}{\textbf{DS-V4-Flash}} & Base & 5.9 & 5.9 & 5.9 & \textbf{78.8} & 38.7 & \textbf{94.0} & 76.7 & \textbf{87.5} & 64.7 \\
 & RAG-BM25 & 11.8 & 0.0 & 17.6 & 67.1 & 45.8 & 32.5 & 72.5 & 83.2 & 53.8 \\
 & LightMem & 0.0 & 0.0 & 0.0 & 72.6 & 44.0 & 63.0 & \underline{85.9} & 75.0 & 59.6 \\
 & SimpleMem & 23.5 & 0.0 & \underline{23.5} & 74.6 & \textbf{56.0} & 78.5 & \textbf{89.2} & 83.6 & \underline{68.5} \\
 & A-Mem & 11.8 & 5.9 & 5.9 & 74.7 & 32.6 & 68.5 & 80.4 & 74.2 & 58.7 \\
 & AutoSkill & 11.8 & 0.0 & 5.9 & 77.0 & 42.1 & 80.0 & 78.5 & 85.6 & 63.0 \\
 & MemSkill & \underline{29.4} & \underline{11.8} & 11.8 & 77.5 & 47.3 & 76.5 & 74.1 & 78.1 & 62.9 \\
 & SkillOpt & 0.0 & 0.0 & 0.0 & 73.8 & 19.7 & \underline{92.0} & 72.8 & \underline{86.6} & 58.8 \\
\cmidrule(l){2-11}
 & SkillWeave & \textbf{82.4} & \textbf{29.4} & \textbf{47.1} & \underline{77.9} & \underline{50.9} & 90.5 & 84.2 & 84.8 & \textbf{74.6} \\
\midrule
\multirow{9}{*}{\textbf{Qwen3.5-27B}} & Base & 0.0 & 0.0 & 0.0 & \textbf{76.6} & 50.0 & \underline{92.5} & 75.9 & \textbf{83.7} & 64.2 \\
 & RAG-BM25 & 11.8 & 0.0 & \underline{11.8} & 72.9 & 52.3 & 52.5 & 72.4 & \underline{82.9} & 58.2 \\
 & LightMem & 0.0 & 0.0 & 0.0 & 71.4 & 39.3 & 70.0 & 74.3 & 74.0 & 56.6 \\
 & SimpleMem & 29.4 & \underline{11.8} & \underline{11.8} & 71.6 & \underline{63.2} & 85.5 & \underline{84.6} & 77.7 & \underline{68.4} \\
 & A-Mem & 17.6 & \underline{11.8} & 5.9 & 71.9 & 51.0 & 88.0 & \textbf{85.3} & 77.8 & 66.3 \\
 & AutoSkill & 0.0 & 0.0 & 0.0 & 70.4 & 49.5 & 81.5 & 74.7 & 75.0 & 60.0 \\
 & MemSkill & \underline{52.9} & 5.9 & \underline{11.8} & 67.6 & 61.2 & 85.5 & 69.0 & 74.5 & 64.0 \\
 & SkillOpt & 0.0 & 0.0 & 0.0 & \underline{76.1} & 36.0 & \textbf{94.0} & 76.2 & 82.1 & 62.1 \\
\cmidrule(l){2-11}
 & SkillWeave & \textbf{82.4} & \textbf{41.2} & \textbf{47.1} & 73.0 & \textbf{67.0} & 88.0 & 73.7 & 79.3 & \textbf{73.0} \\
\midrule
\multirow{6}{*}{\textbf{Gemini-3.7-Flash}} & Base & 0.0 & 0.0 & 0.0 & \textbf{81.3} & 52.0 & \underline{93.5} & \textbf{81.8} & 78.8 & 66.1 \\
 & RAG-BM25 & 0.0 & 0.0 & 0.0 & 71.9 & 53.6 & 53.0 & 71.1 & 77.8 & 56.0 \\
 & LightMem & 0.0 & 5.9 & 0.0 & 75.8 & 44.7 & 91.5 & 79.4 & 76.0 & 63.2 \\
 & SimpleMem & \underline{52.9} & \underline{17.6} & \underline{41.2} & 76.1 & \underline{63.1} & \textbf{94.5} & 74.7 & \textbf{81.7} & \underline{71.5} \\
 & A-Mem & 0.0 & 5.9 & 5.9 & 77.7 & 48.2 & 90.0 & 79.5 & \underline{79.5} & 64.6 \\
\cmidrule(l){2-11}
 & SkillWeave & \textbf{94.1} & \textbf{41.2} & \textbf{58.8} & \underline{79.2} & \textbf{74.9} & 89.5 & \underline{81.5} & 69.0 & \textbf{77.0} \\
\bottomrule
\end{tabular}
}
\end{table}

%% file: tab/deterministic_eval.tex
\begin{table}[!htbp]
\caption{Normalized scores ($\times 100$) on the five purely deterministic MemoryBench sub-benchmarks (250 test items total; zero LLM-judge involvement). $p$-values are from two-sided paired $t$-tests over the 250 item scores.}
\label{tab:deterministic_eval}
\centering
\resizebox{0.92\textwidth}{!}{\footnotesize
\begin{tabular}{lcccc}
\toprule
\textbf{Backbone} & \textbf{Base} & \textbf{SimpleMem} & \textbf{SkillWeave} & \textbf{SkillWeave $-$ SimpleMem ($p$-value)} \\
\midrule
DS-V4-Flash & 37.3 & 41.5 & \textbf{49.8} & $+$8.3 ($p = 6.9 \times 10^{-5}$) \\
Qwen3.5-27B & 39.3 & 46.6 & \textbf{54.7} & $+$8.1 ($p = 2.5 \times 10^{-5}$) \\
Gemini-3.7-Flash & 51.2 & 56.7 & \textbf{63.2} & $+$6.5 ($p = 5.0 \times 10^{-5}$) \\
\bottomrule
\end{tabular}
}
\end{table}

%% file: tab/cross_judge_luna.tex
\begin{table}[!htbp]
\caption{Cross-provider re-evaluation using \texttt{gpt-6-luna} ($\times 100$). ``Best Baseline'' denotes the highest-scoring baseline in each column on DS-V4-Flash and Qwen3.5-27B; on Gemini-3.7-Flash, SimpleMem is the strongest baseline across MemoryBench. ``MB Avg.'' is the unweighted three-domain MemoryBench mean, and ``ELB'' is raw rubric F1 on ExpertLongBench.}
\label{tab:cross_judge_luna}
\centering
\resizebox{\textwidth}{!}{\footnotesize
\begin{tabular}{llccccc}
\toprule
\textbf{Backbone} & \textbf{Method} & \textbf{Legal} & \textbf{Acad.\,\&\,Know.} & \textbf{Open-Domain} & \textbf{MB Avg.} & \textbf{ELB} \\
\midrule
\multirow{2}{*}{\textbf{DS-V4-Flash}} & Best Baseline & 33.4 & 55.3 & 54.3 & 46.3 & 33.7 \\
& SkillWeave & \textbf{41.9} ($+$8.5) & \textbf{56.0} ($+$0.7) & \textbf{64.3} ($+$10.0) & \textbf{54.1} ($+$7.8) & \textbf{35.2} ($+$1.5) \\
\midrule
\multirow{2}{*}{\textbf{Qwen3.5-27B}} & Best Baseline & 36.5 & 54.2 & 54.5 & 48.1 & \textbf{33.9} \\
& SkillWeave & \textbf{44.2} ($+$7.7) & \textbf{55.2} ($+$1.0) & \textbf{62.1} ($+$7.6) & \textbf{53.9} ($+$5.8) & 33.8 ($-$0.1) \\
\midrule
\multirow{2}{*}{\textbf{Gemini-3.7-Flash}} & SimpleMem & 47.1 & 55.4 & 60.3 & 54.3 & 34.4 \\
& SkillWeave & \textbf{53.8} ($+$6.7) & \textbf{56.1} ($+$0.8) & \textbf{66.7} ($+$6.4) & \textbf{58.9} ($+$4.6) & \textbf{36.0} ($+$1.6) \\
\bottomrule
\end{tabular}
}
\end{table}

%% file: tab/length_controls.tex
\begin{table}[!htbp]
\caption{Response-length calibration controls on Legal (DS-V4-Flash, $\times 100$, judge: DeepSeek-V4-Pro). For SkillWeave variants, $\Delta$ is relative to default SkillWeave (50.1). For baseline rows, $\Delta$ is relative to each baseline's uncompacted score in Table~\ref{tab:main} (39.5, 42.7, 45.5, and 41.5).}
\label{tab:length_controls}
\centering
\resizebox{0.96\textwidth}{!}{\footnotesize
\begin{tabular}{llccc}
\toprule
\textbf{Group} & \textbf{Setting} & \textbf{Score} & \textbf{$\Delta$} & \textbf{Triggered Cases} \\
\midrule
\multirow{5}{*}{\textbf{SkillWeave}} & Per-skill adaptive percentiles (default) & \textbf{50.1} & -- & 14 / 241 (5.8\%) \\
& Always compress (unconditional revision pass) & 49.4 & $-$0.7 & 241 / 241 (100.0\%) \\
& Compress to a random threshold & 47.8 & $-$2.3 & 145 / 241 (60.2\%) \\
& w/o length stats (no post-hoc calibration) & 46.9 & $-$3.2 & 0 / 241 (0.0\%) \\
& Compress to a fixed length (domain-wide percentiles) & 45.6 & $-$4.5 & 41 / 241 (17.0\%) \\
\midrule
\multirow{4}{*}{\textbf{Baselines + Fixed Compaction}} & Base + fixed compaction & 38.8 & $-$0.7 & \multirow{4}{*}{21 to 46 / 241} \\
& SimpleMem + fixed compaction & 42.7 & 0.0 & \\
& A-Mem + fixed compaction & 45.4 & $-$0.1 & \\
& AutoSkill + fixed compaction & 41.2 & $-$0.3 & \\
\bottomrule
\end{tabular}
}
\end{table}

%% file: tab/neg_trigger_controls.tex
\begin{table}[!htbp]
\caption{Negative-trigger evolution and filtering controls on Legal ($\times 100$). $\Delta$ is relative to default SkillWeave on the corresponding backbone.}
\label{tab:neg_trigger_controls}
\centering
\resizebox{0.90\textwidth}{!}{\footnotesize
\begin{tabular}{llcc}
\toprule
\textbf{Backbone} & \textbf{Variant} & \textbf{Score} & \textbf{$\Delta$} \\
\midrule
\multirow{5}{*}{\textbf{DS-V4-Flash}} & SkillWeave (co-evolving soft exclusions) & \textbf{50.1} & -- \\
& Frozen initial exclusions (fixed after first batch) & 48.0 & $-$2.1 \\
& w/o neg.\ triggers (exclusions hidden at inference) & 47.8 & $-$2.3 \\
& Trained without exclusions & 47.1 & $-$3.0 \\
& Hard neg.\ filter (lexical-overlap drop) & 43.1 & $-$6.9 \\
\midrule
\multirow{2}{*}{\textbf{Qwen3.5-27B}} & SkillWeave (co-evolving soft exclusions) & \textbf{52.7} & -- \\
& Hard neg.\ filter (lexical-overlap drop) & 40.8 & $-$11.9 \\
\bottomrule
\end{tabular}
}
\end{table}

%% file: tab/autoskill_frozen_kb.tex
\begin{table}[!htbp]
\caption{Controlled comparison when AutoSkill (\texttt{AS}) shares the exact frozen knowledge base (\texttt{AS+KB}) built by SkillWeave (\texttt{SW}) on DS-V4-Flash ($\times 100$). Costs are in USD at \$0.14/M input and \$0.28/M output, with the shared KB build cost (\$1.18, \$0.98, and \$1.30 on Legal, Academic\,\&\,Knowledge, and Open-Domain) included in \texttt{AS+KB}.}
\label{tab:autoskill_frozen_kb}
\centering
\resizebox{\textwidth}{!}{\footnotesize
\begin{tabular}{lcccc cc}
\toprule
\textbf{Domain} & \textbf{AS} & \textbf{AS+KB} & \textbf{SW} & \textbf{SW $-$ (AS+KB) [95\% CI]} & \textbf{Build Calls (Cost): AS+KB vs.\ SW} & \textbf{Test / Total Cost: AS+KB vs.\ SW} \\
\midrule
Legal & 41.5 & 46.1 & \textbf{50.1} & $+$3.9 [$+$1.0, $+$6.9] ($p{=}0.009$) & 2,640+KB (\$5.49) vs.\ 996 (\textbf{\$1.60}) & \$0.66 / \$6.15 vs.\ \$0.25 / \textbf{\$1.85} \\
Acad.\,\&\,Know. & 67.1 & 67.6 & \textbf{68.8} & $+$1.2 [$-$0.8, $+$3.2] ($p{=}0.23$) & 3,320+KB (\$5.78) vs.\ 1,357 (\textbf{\$1.33}) & \$0.29 / \$6.07 vs.\ \$0.40 / \textbf{\$1.73} \\
Open-Domain & 63.0 & 63.3 & \textbf{74.6} & $+$11.3 [$+$7.6, $+$15.1] ($p{<}10^{-8}$) & 11,816+KB (\$6.96) vs.\ 1,591 (\textbf{\$1.69}) & \$0.36 / \$7.32 vs.\ \$0.51 / \textbf{\$2.21} \\
\midrule
\textbf{Avg.} & 57.2 & 59.0 & \textbf{64.5} & \textbf{$+$5.5} & -- & -- \\
\bottomrule
\end{tabular}
}
\end{table}

%% file: tab/grouping_controls.tex
\begin{table}[!htbp]
\caption{Capacity and call-budget-matched $2\times 2$ grouping and naming controls on Legal (DS-V4-Flash, $\times 100$). Three-seed controls report mean $\pm$ standard deviation and stratified bootstrap 95\% confidence intervals relative to default SkillWeave.}
\label{tab:grouping_controls}
\centering
\resizebox{0.96\textwidth}{!}{\footnotesize
\begin{tabular}{lccc}
\toprule
\textbf{Setting} & \textbf{Score} & \textbf{\#Skills} & \textbf{$\Delta$ [95\% CI]} \\
\midrule
SkillWeave (semantic grouping + explicit topic names) & \textbf{50.1} & 8 & -- \\
Random grouping + neutral IDs (3 seeds) & 48.1 $\pm$ 2.7 & 7 to 9 & $-$2.0 [$-$5.8, $+$1.9] \\
w/o clustering (log-by-log updates) & 47.8 & 36 & $-$2.2 \\
Random grouping + explicit topic names (3 seeds) & 46.0 $\pm$ 2.7 & 7 to 9 & $-$4.1 [$-$7.9, $-$0.5] ($p{=}0.030$) \\
Semantic grouping + neutral IDs (3 seeds) & 45.8 $\pm$ 0.5 & 3 to 8 & $-$4.3 [$-$7.3, $-$1.3] ($p{=}0.004$) \\
Single topic (one coarse topic per cluster) & 45.0 & 8 & $-$5.1 \\
\bottomrule
\end{tabular}
}
\end{table}

%% file: tab/opendomain_context.tex
\begin{table}[!htbp]
\caption{Open-Domain task-group scores ($\times 100$) and median injected tokens per query on DS-V4-Flash. ``DialSim BB / Fr / Of'' denotes BigBang, Friends, and TheOffice ($n{=}17$ each), and ``Other 4 Tasks'' is the item-weighted mean over the 4 non-memory tasks (233 items). In the budget-capped SkillWeave row, cumulative KB retrieval per query is capped at SimpleMem's exact median budget (919 characters, ${\sim}253$ median tokens).}
\label{tab:opendomain_context}
\centering
\resizebox{\textwidth}{!}{\footnotesize
\begin{tabular}{lcccccc}
\toprule
\textbf{Method} & \textbf{DialSim BB / Fr / Of} & \textbf{Locomo ($n{=}50$)} & \textbf{Other 4 Tasks ($n{=}233$)} & \textbf{OD Total ($n{=}334$)} & \textbf{Memory-4 Tok} & \textbf{Other-4 Tok} \\
\midrule
RAG-BM25 & 11.8 / 0.0 / 17.6 & 45.8 & 65.1 & 53.8 & 3,910 & 4,019 \\
LightMem & 0.0 / 0.0 / 0.0 & 44.0 & 76.0 & 59.6 & 148 & 213 \\
A-Mem & 11.8 / 5.9 / 5.9 & 32.6 & 75.4 & 58.7 & 488 & 4,048 \\
AutoSkill & 11.8 / 0.0 / 5.9 & 42.1 & 80.0 & 63.0 & 5,985 & 26 \\
SimpleMem & 23.5 / 0.0 / 23.5 & \textbf{56.0} & 82.8 & 68.5 & 200 & 191 \\
\midrule
SkillWeave (KB capped at 919 chars) & 41.2 / 23.5 / 23.5 & 42.4 & \textbf{84.4} & 69.7 & ${\sim}$253 (KB) & 1,596 (Skill) \\
SkillWeave (default) & \textbf{82.4} / \textbf{29.4} / \textbf{47.1} & 50.9 & \textbf{84.4} & \textbf{74.6} & 3,392 (KB) & 1,596 (Skill) \\
\bottomrule
\end{tabular}
}
\end{table}

%% file: tab/skillopt_calls.tex
\begin{table}[!htbp]
\caption{Exact call breakdown of SkillOpt's accumulation phase on Legal (960 total training logs, 601 feedback-bearing logs split 2:1 into 401 training and 200 validation items across 44 steps). Evaluating one rollout without a ground-truth scorer requires 2 LLM calls (1 target-model generation plus 1 judge call against recorded user feedback).}
\label{tab:skillopt_calls}
\centering
\resizebox{0.96\textwidth}{!}{\footnotesize
\begin{tabular}{llc}
\toprule
\textbf{Accumulation Phase} & \textbf{Calculation} & \textbf{Calls (Share)} \\
\midrule
Selection-gate validation & Initial skill (1) $+$ 38 candidate skills $\times$ 200 items $\times$ 2 (5 steps hit cache, 1 yielded no edits) & \textbf{15,600 (80.3\%)} \\
Training batch rollouts & 4 epochs $\times$ 401 training items $\times$ 2 & 3,208 (16.5\%) \\
Slow-update rollouts \& reflection & Slow-update sampling (240) $+$ minibatch reflection, merging, and ranking (389) & 629 (3.2\%) \\
\midrule
\textbf{Total Build Calls} & -- & \textbf{19,437 (100.0\%)} \\
\bottomrule
\end{tabular}
}
\end{table}